%% file: main.tex
\pdfoutput=1
\documentclass{article}
\usepackage{microtype,graphicx,booktabs}
\usepackage[hyperfootnotes=false,bookmarksnumbered=true,bookmarksdepth=2]{hyperref}
\let\preprintaddcontentsline\addcontentsline
\usepackage[preprint]{icml2027}
\let\addcontentsline\preprintaddcontentsline
\usepackage{amsmath,amssymb,array,colortbl,balance}
\definecolor{TableStripe}{HTML}{F1F4F8}
\newcommand{\TableHead}[1]{\textbf{#1}}
\newcolumntype{B}{>{\bfseries}r}
\usepackage[T1]{fontenc}
\hypersetup{pdfsubject={Preprint on verifier feedback for report revision}}
\icmltitlerunning{From Flags to Fixes}
\begin{document}
\twocolumn[
\icmltitle{From Flags to Fixes:\\What Should Verifiers Tell LLM Writing Agents?}
\begin{icmlauthorlist}
\icmlauthor{Xing Zhang}{aws}
\icmlauthor{Guanghui Wang}{aws}
\icmlauthor{Yanwei Cui}{aws}
\icmlauthor{Ziyuan Li}{hsbc}
\icmlauthor{Wei Qiu}{hsbc}
\icmlauthor{Bing Zhu}{hsbc}
\icmlauthor{Peiyang He}{aws}
\end{icmlauthorlist}
\icmlaffiliation{aws}{AWS Forward Deployed Engineering}
\icmlaffiliation{hsbc}{HSBC Holdings Plc., HSBC Technology Center, China}
\icmlcorrespondingauthor{Peiyang He}{peiyan@amazon.com}
\icmlkeywords{Double Ratchet, language model agents, verifier feedback, tool-assisted revision, skill learning}
\vskip 0.3in
]
\printAffiliationsAndNotice{}

\begin{abstract}
When a verifier finds a numerical error in a report, it can flag the faulty claim, supply a value calculated from the sources, or do both. We use Double Ratchet to build reusable checks from errors in development drafts. On new reports, we hold the draft and sources fixed and vary the feedback a Qwen writing agent receives. Across twelve emissions reports, identifying the faulty entries and giving repair advice fixed none of the 35 numerical errors. Supplying calculated values alone fixed 33, and supplying both values and diagnoses fixed all 35. The writer could also use calculations from programs originally written for other reports. Across eight new country pairs, it reported all six requested values correctly in 94 of 96 revisions with these programs. Distilling feedback into writing instructions gave no consistent gain on later tasks. The clearest benefit came from keeping the calculation available when the writer revised its report.
\end{abstract}

\input{introduction.tex}

\input{method.tex}

\input{correction.tex}

\input{cached_plans.tex}

\input{learning.tex}

\input{diagnostics.tex}

\input{reference_tasks.tex}

\input{related_work.tex}

\input{discussion.tex}

\section*{Impact Statement}
A report with a fully correct numerical panel can still reverse a comparison in prose. In decision support, presenting the underlying units and source quantities alongside a correction would let a reader inspect the finding and its interpretation separately. The studies measure model outputs and automated preferences. They do not measure decisions made by human readers.

\section*{AI Assistance}
The experiments used language models in the writer, critic, check-author, skill-updater, and assessor roles described above. Codex also assisted with implementation, analysis, and manuscript preparation.

\clearpage
\nobalance
\pdfbookmark[1]{References}{preprint.references}

\input{main.bbl}
\clearpage
\appendix
\input{appendix.tex}

\end{document}

%% file: introduction.tex
\section{Introduction}

In a report comparing Ukraine and Kazakhstan, a language model claimed that Kazakhstan's consumption-based emissions were 12\% above its territorial emissions. A check built on other countries used the source records to calculate that they were about 22\% lower. Given that value, the writer corrected the number in its table. Its prose still said that consumption emissions \emph{exceed} territorial emissions.

Many reports combine claims that can be checked against a source with judgments about what those claims mean. Even when a verifier can identify an error, it has a choice about what to return. It can mark the faulty entry, explain the problem, or supply the calculation needed to revise it. A separate update step can also turn that feedback into instructions for the writer's next assignment.

Earlier Double Ratchet studies asked whether a grader learned from examples could guide an agent \citep{zhang2026grader,zhang2026verifier}. Our reanalysis of those runs shows that the report grader abstained on every defective held-out output when its selection safeguards were disabled (Appendix~\ref{app:grader-coverage}). That audit tells us which errors the grader recognized. Here we ask what information lets the writer repair an error once it has been found. We give the same writer different messages about the same draft and score each revision against the sources.

Our contributions are threefold.
\begin{enumerate}
\item \textbf{Checks that return evidence.} We use a common feedback interface for two kinds of checks learned from development drafts. A calculation can supply the expected value of a claim. A focused question can return the passage and source evidence behind an objection, even when the combined checks pass the report (Section~\ref{sec:method}).
\item \textbf{A direct test of what helps a revision.} We separate knowing which entry is wrong from knowing what value belongs there. On the numerical reports, giving the writer the calculated value accounted for nearly all of the repair benefit (Section~\ref{sec:correction}).
\item \textbf{Two tests of what transfers.} Reusing a calculator program helped the writer fix new reports (Section~\ref{sec:cached}). Learning textual instructions from feedback gave no consistent advantage on later assignments (Section~\ref{sec:validation}). We examine how well the assessments capture broader report quality in Section~\ref{sec:assays}.
\end{enumerate}

\begin{figure*}[t]
\centering
\includegraphics[width=\textwidth]{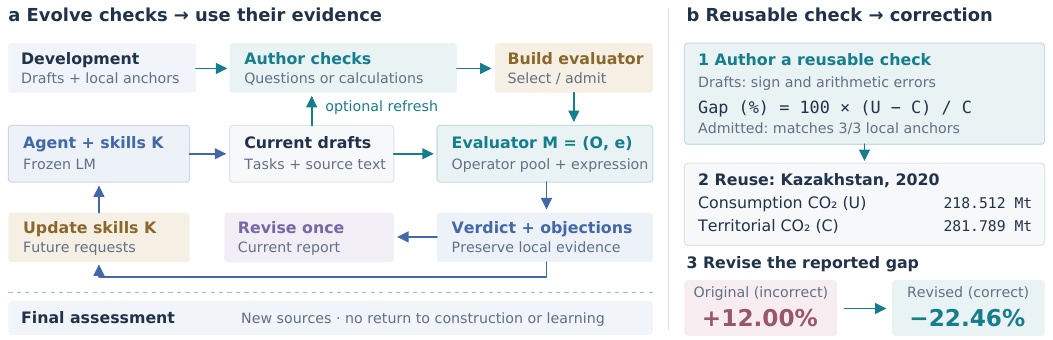}
\caption{Double Ratchet constructs checks from weaknesses in development drafts. Panel (a) traces how a frozen evaluator supplies evidence to a writer or skill learner. Panel (b) follows one authored calculation from admission to the correction it supports on a new report.}
\label{fig:architecture}
\end{figure*}

%% file: method.tex
\section{Double Ratchet}
\label{sec:method}

Double Ratchet takes its name from two update loops, one for the checks and one for the writer's instructions. The first builds reusable checks from development drafts. Together, the selected checks act as the verifier on a new draft. For a revision, the writer receives the verifier's objections and evidence alongside the draft and its sources. For learning, a separate model uses that feedback to update the instructions the writer receives on future assignments (Figure~\ref{fig:architecture}). Updating the verifier's checks during learning is called a \emph{refresh}.

Throughout, a task $x$ consists of a request and sources. The frozen writer $\pi$ produces a report $y=\pi(x;K)$ with instructions $K$ supplied in context. Training tasks provide drafts. Development examples with local reference judgments, called \emph{anchors}, guide check selection. These references can come from source calculations or from fallible model critiques. Separate audit tasks measure how well the selected checks and learned instructions work on new reports.

\subsection{What a Check Returns}

A detector is a reusable check for one weakness. It may inspect structure,
execute a calculation, or ask an LLM a focused question. Applied to a task
and output, it returns a verdict and supporting evidence:
\begin{equation}
o_j(x,y)=(v_j,d_j),\qquad
v_j\in\{\textsc{drawback},\textsc{clean},\bot\}.
\end{equation}
Here $\bot$ denotes abstention and $d_j$ records the failure class and evidence.
\textsc{Clean} means only that this check found no weakness.

The library $\mathcal O$ stores each check as an \emph{operator}, together with its provenance and lifecycle state. An evaluator $M=(\mathcal O,e)$ combines selected checks
through an expression $e$. OR flags an output when any selected check objects;
a threshold requires a specified number of objections.
Abstaining checks are excluded, and a combination with no opinions abstains.

More precisely, let $J(e)$ be the operators consulted by expression $e$.
The learner receives both the aggregate verdict $V_e$ and the objection set
\begin{equation}
\mathcal F_e(x,y)=
\{(j,d_j):j\in J(e),\ v_j=\textsc{drawback}\}.
\label{eq:objections}
\end{equation}
For a threshold-two expression, one firing operator gives
$V_e=\textsc{clean}$ while $\mathcal F_e$ contains one objection. The objection set in Equation~\ref{eq:objections} preserves the cited evidence for the learner.
For example, a source-conflict check can identify a discrepancy in two growth rates and cite the spans that disagree. Supplying only the aggregate verdict would discard that information. We test this choice by withholding the objections from one otherwise matched learner.

\subsection{Constructing the Evaluator}

Construction begins with current outputs, feedback, and permitted development
evidence. The author looks for a weakness that existing checks miss and
proposes a narrow check that could apply to other outputs.
Local references support admission or selection; disagreement between checks
alone does not identify the correct judgment.

\paragraph{Executable checks for numerical evidence.}
For a numerical claim, the check computes a reference value from the task sources. Given development drafts and their
criticisms, an author composes named source quantities, finite constants, and
$+,-,\times,\div$ into a calculation. For the Kazakhstan example the author proposed $100(U-C)/C$, where $U$ and $C$ refer to the second country's consumption-based and territorial emissions in the final year. A human supplies the six required quantities, sixteen bindings (four fields for each country and date), and two unit conversions. The author chooses the arithmetic and its operands.

Admission requires a valid expression and agreement with all three local
development anchors. On a new report, the check computes an expected value
from the new sources, compares it with the reported entry, and returns the
entry ID, expected value, and repair instruction when inconsistent.
If execution fails, the check abstains. Audit answers are unavailable to the check or reviser. The starting checks, called \emph{seed checks}, verify that the numerical panel (the table of six requested quantities) is present, that units are correct, and that a copied value matches the source. Authored checks add the derived comparisons.

The evaluator flags a report whenever an admitted check objects. In the research-report experiments below, development examples also determine how the questions are combined.

\paragraph{One-step correction.}
With the admitted library frozen, the agent writes a draft, the evaluator
checks it against the task sources, and the same writer revises it once
using $\mathcal F_e$ and the original sources. The revision prompt asks it
to preserve correct evidence and useful narrative, treating feedback as
fallible. No skill update occurs. Figure~\ref{fig:architecture}b shows an
actual check and its correction on new sources. Appendix~\ref{sec:numerical-prompts} gives the author and reviser prompts.

\paragraph{Question-based checks.}
The research-report learning studies start with three
general checks for unsupported facts, source contradictions, and explicit task omissions. They permit two initial additions and two proposals per refresh,
capped at seven operators. Questions are evaluated together in one call per
report. Batching reduces request overhead but does not make errors independent.
General checks, model-critiqued examples, and task sources provide
development supervision without a complete report rubric.

Selection evaluates single questions and OR or two-vote compositions of at most four questions. Among $N_d$ reference-defective reports, $n_d$ are correctly
flagged; among $N_c$ reference-clean reports, $n_c$ are correctly passed.
Retaining abstentions in these denominators gives
\begin{equation}
S_{\rm full}(M)=\frac{2n_d/N_d+n_c/N_c}{3}.
\label{eq:full}
\end{equation}
If a class is absent, the weighted average uses only observed classes.
Reference abstentions do not become clean labels. Ties favor coverage and
fewer operators, then a fixed canonical ordering. During refresh, candidate
and incumbent expressions are scored on the same newly evaluated anchor
responses; replacement requires strict improvement. Authored checks can
remain unused.

Keeping abstentions in the denominators prevents silence from counting as
correct classification. The agreement score in Equation~\ref{eq:full} can overfit ten examples. Revision utility is measured separately.

\subsection{Evidence-Guided Skill Learning}

To assess learning, we compare the writer's performance on new tasks with its own performance before skill learning and with its performance after learning from another kind of feedback. Let $Q(x,y)$ denote the aspect of usefulness measured by an independent assessment.

Let $K_B^M$ be the skill bank learned with evaluator $M$ under budget $B$.
We write these two learning effects as
\begin{equation}
\begin{aligned}
U(M;B)&=\mathbb E[Q(x,\pi(x;K_B^M))-Q(x,\pi(x;\varnothing))],\\
\Delta(M,C;B)&=U(M;B)-U(C;B).
\end{aligned}
\label{eq:utility}
\end{equation}
In Equation~\ref{eq:utility}, $U$ compares the learned skills with the writer's starting instructions. $\Delta$ compares two ways of learning those skills, using evaluator $M$ or a control $C$ such as feedback from seed checks alone. The expectations average over tasks and learning runs. When the assessment is a pairwise preference, we compare the two reports directly and report net preference for each contrast.

Skill synthesis receives the evaluator version, consulted checks, verdicts,
and objections with their evidence. The learner also receives the task and
sources so it can check the fallible criticism.

The research-report learner supplies its full bank of at most six concise skills on each request. Within each experiment, arms share the update prompt, source access,
feedback-length ceiling, and phase schedule. This holds the learner interface
fixed; it does not rerun Ratchet's longer retrieval and
retirement process \citep{zhang2026ratchet}. Optional refresh uses the current
skill-conditioned reports.

\begin{algorithm}[t]
\caption{Persistent learning with optional evaluator refresh}
\label{alg:double}
\begin{algorithmic}[1]
\REQUIRE Training $T$, anchors $A$, utility probes $D_{\rm util}$, admission probes $D_{\rm admit}$, fixed budgets
\STATE Initialize $K_0=\varnothing$; author checks and select $M_0$ using $A$.
\FOR{each prespecified phase $k$}
  \STATE Freeze $K_k$ and $M_k$; set $M_{k+1}=M_k$ by default.
  \STATE Generate current reports $R_k$ on the scheduled training tasks.
  \STATE Evaluate $R_k$ and preserve consulted objections with evidence.
  \STATE Propose $K'$ using the common skill-learning rule.
  \STATE Set $K_{k+1}=K'$ if admission is disabled or $K'$ passes on $D_{\rm admit}$. Otherwise set $K_{k+1}=K_k$.
  \IF{refresh is enabled and another phase remains}
    \STATE Propose checks from $R_k$, its feedback, and the current pool.
    \STATE Shortlist expressions using unchanged anchors $A$.
    \STATE Select $M_{k+1}$ by anchor agreement or revision utility on $D_{\rm util}$.
  \ENDIF
\ENDFOR
\STATE Freeze final artifacts; assess them on separate audit tasks.
\end{algorithmic}
\end{algorithm}

Algorithm~\ref{alg:double} summarizes controlled research-report learning.
The seed-only condition restricts selection to the starting checks. Freezing the evaluator keeps its selected checks fixed as the writer learns. Each final skill bank is fixed before it is tested on new tasks.

\subsection{Optional Refresh and Admission}
\label{sec:utility-selection}

Two studies test whether to update the evaluator as the writer acquires skills. Both start with the same constructed evaluator. The first compares updating its checks, keeping them fixed, and using ordinary critique with memory. The second also tests two rules for accepting updates.
Revision-utility selection compares a revision using criticism with
reconsideration alone on four development probes. A null critic
scores zero; a candidate must have positive mean preference to replace it.
Skill admission compares a proposed bank with its incumbent on four separate
probes, requiring at least two more wins than losses and no negative
bundle margin. Both are noisy development rules, not safety guarantees.

The separate experiment in Appendix~\ref{sec:independent-supplement} keeps the feedback procedures fixed and accepts every skill update. Appendix~\ref{sec:earlier-studies} gives the comparisons that test refresh and admission.

%% file: correction.tex
\section{Correcting a Report with Constructed Checks}
\label{sec:correction}

\subsection{Which Feedback Helps a Writer Revise?}

The writer compares two countries using public CO$_2$ records \citep{owid2026co2}. Each report contains a short narrative and a numerical panel listing the six requested quantities. The quantities include emissions per person and the gap between consumption-based and territorial emissions. All six can be scored against the sources, even though the request allows several reasonable interpretations and recommendations.

In the development pilot (Appendix~\ref{sec:correction-pilot}), Qwen3 Next benefits from constructed feedback. A Sonnet writer repairs every initial error under all four revision conditions. We therefore confirm the
Qwen result under a protocol fixed before collecting new results.
Three construction runs each generate fresh
Qwen drafts and critiques on three development country pairs. Sonnet~4.6 authors
up to five arithmetic checks, admitted against the numerical anchors.
All libraries are frozen before generating twelve audit reports about
24 previously unused countries, with four reports assigned to each construction.
The source years also change from the pilot's 2012/2022 to 2005/2020.
Qwen writes one original per task, then revises it once with constructed
checks, seed checks, ordinary Qwen critique, or reconsideration without
external criticism. Sources, initial reports, fixed task-strategy guidance,
and revision opportunities are matched.

An independent Decimal implementation scores the numerical panel
using canonical source values, rather than running the authored checks.
A value is incorrect if its absolute error exceeds both 0.05 output units
and 0.5\% of the reference magnitude. Wrong units and omissions also fail.
We retain all twelve pairs. Paired 95\% intervals use 20,000 country-pair bootstrap
draws; exact sign-flip tests receive Holm correction across the three planned
constructed-versus-control contrasts. Intervals condition on the three
realized libraries. Appendix~\ref{sec:correction-confirmation-supplement} gives the country assignments and per-construction results.

\begin{table}[t]
\caption{One Qwen revision per original. Correct counts all 72 entries. Fixed and damaged count changes to originally incorrect and correct entries, respectively. The last three controls were added after the confirmation.}
\label{tab:repair}
\centering\small
\begin{tabular}{@{}lrrr@{}}
\toprule
Feedback & Correct & Fixed & Damaged\\
\midrule
Original & 37 & -- & --\\
\textbf{Constructed checks} & \textbf{72} & 35 & 0\\
Seed checks & 37 & 0 & 0\\
Qwen critique & 66 & 31 & 2\\
Reconsideration & 37 & 0 & 0\\
\midrule
Qwen calculator & 62 & 25 & 0\\
Sonnet calculator & 72 & 35 & 0\\
Sonnet critique & 56 & 19 & 0\\
\bottomrule
\end{tabular}
\end{table}

With constructed checks, the writer corrected all 35 initial errors and preserved every correct entry. It finished with 72/72 correct entries, compared with 37/72 after seed checks or reconsideration (Table~\ref{tab:repair}).
The paired gain is 48.6 percentage points (pp), with interval $[40.3,56.9]$ and Holm $p=0.0015$.
All twelve panels improve over reconsideration.
Ordinary Qwen critique reaches 66/72. The smaller constructed-versus-critique gain
is 8.3 pp, $[2.8,15.3]$, with exact adjusted $p=0.0625$. The checks finish ahead on five reports and tie on seven.

\begin{figure*}[t]
\centering
\includegraphics[width=\textwidth]{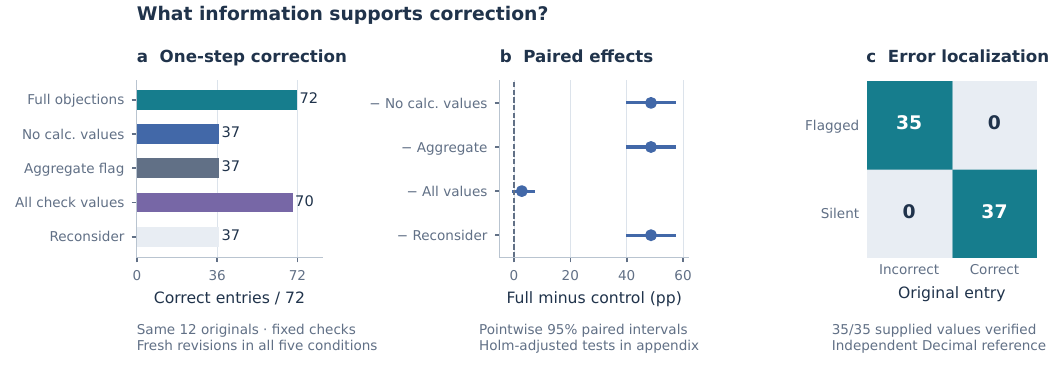}
\caption{What makes numerical feedback useful? All five conditions receive
fresh revisions of the same twelve originals. (a) Correct entries out of 72.
(b) Full-minus-control effects with pointwise 95\% country-pair intervals.
(c) Check localization against independent numerical references. Removing
calculated values eliminates the correction gain; supplying all calculated
values preserves most of it. No narrative-quality score is inferred.}
\label{fig:correction-interface}
\end{figure*}

\paragraph{Which part of the message helped?}
We held the checks fixed and obtained fresh revisions of the same twelve drafts under five feedback conditions (Figure~\ref{fig:correction-interface}). The checks identified every original error and supplied the correct value for each. When the writer received the location, diagnosis, and repair advice but no calculated value, it fixed none of the 35 errors. An overall flag and reconsideration alone gave the same result. Full feedback improved accuracy by 48.6 percentage points over each of those three conditions (95\% interval $[40.3,56.9]$, Holm-adjusted $p=0.0020$).

Giving the writer all calculated values without flagging errors yielded 70/72 correct entries. Adding the diagnoses brought the total to 72/72, a difference of 2.8 percentage points (95\% interval $[0.0,6.9]$, Holm-adjusted $p=0.50$). The large gain came from supplying the calculation. Restricting that evidence to the entries marked wrong gave little additional benefit here. Appendix~\ref{sec:interface-supplement} specifies what each message contained.

The libraries compute these values from each new source record, reusing the
development-authored expressions. Direct-calculation controls put this reuse
in context: they plan fresh arithmetic for each original before one Qwen
revision, using the same source bindings and primitives but no stored checks
or anchors. A Qwen planner reaches 62/72. When Sonnet plans the arithmetic, the writer reaches 72/72, matching constructed checks.
Ordinary Sonnet critique reaches 56/72. Table~\ref{tab:repair}
includes these exploratory comparisons on the same twelve originals.
Reusable checking costs \$0.179 including all three constructions, versus
\$0.290 for Sonnet calculation. These costs include original generation, revisions, and retries. They price a fresh plan on every report. Section~\ref{sec:cached} tests revisions using an existing plan.

The independent scorer verifies only the numerical panel. The corrected Kazakhstan report still reverses the comparison in its prose (Appendix~\ref{sec:numerical-example}).

%% file: cached_plans.tex
\subsection{Can a Writer Use a Calculator Built for Another Report?}
\label{sec:cached}

Sonnet originally generated a fresh calculator program for each of the twelve confirmation reports. We kept all twelve programs and ran them on eight other country pairs from 2010 and 2021. Each of the eight existing Qwen drafts received one fresh revision per program. The writer saw the new sources, its original draft, and the program's output IDs and values. It received neither error flags nor audit answers. Each original was also revised once with a constructed library and once through reconsideration alone.

\begin{table}[t]
\centering\small
\caption{Numerical accuracy after one revision on eight new country pairs. Every saved Sonnet program is used on every draft, giving twelve revisions per draft for that row. A complete panel has six correct entries.}
\label{tab:writer-transfer}
\begin{tabular}{@{}lrr@{}}
\toprule
Feedback & Correct entries & Complete panels\\
\midrule
Original draft & 28/48 & 0/8\\
Reconsideration & 28/48 & 0/8\\
Constructed checks & 48/48 & 8/8\\
Cached Sonnet values & 574/576 & 94/96\\
\bottomrule
\end{tabular}
\end{table}

With the saved programs, the writer got all six numerical entries right in 94 of 96 revisions (Table~\ref{tab:writer-transfer}). All 96 revisions preserved every originally correct entry. In the two incomplete panels, the program had computed the right value but the writer retained the original number. One value appeared under an alternate field ID. The other carried the requested ID. The comparison is descriptive. The twelve program-specific revisions of a draft share its source and starting errors.

The source representation matters. With population expressed in persons, eleven Sonnet programs supplied every derived value under its requested ID. The twelfth used \texttt{E4\_check} for the coal-share change. Expressing the same populations in millions exposed a per-person conversion error in all three constructed libraries. Only two Sonnet plans supplied all values under the requested IDs in both representations. Appendix~\ref{app:reuse} details the program replay. The matched writer trial used the original units (Appendix~\ref{app:cached-writer}).

%% file: learning.tex
\section{Can Feedback Teach the Writer?}
\label{sec:validation}

So far the writer has been able to consult a calculation while revising. Could it learn enough from those repairs to do better on its next assignment? In a pilot, we distilled six repair examples into short writing instructions. On each new task the writer used those instructions and the sources to produce a report in one pass. On four new country pairs it produced 11/24 correct entries, compared with 14/24 using its original writing strategy. An assessment of the full reports also found no overall advantage (Appendix~\ref{sec:section-assessment}). We next test whether feedback about reasoning and attribution can teach skills that transfer across research topics.

\subsection{Persistent Learning on Research Reports}

For research reports, the writer must synthesize papers and decide which conclusions their findings support. We ran the learning procedure three times. In each run, Sonnet wrote and critiqued ten development reports and proposed up to two new checks. A fixed selection rule chose the combination using the development labels (Equation~\ref{eq:full}).

Four learners then wrote eighteen training reports apiece over the same three phases. One received objections and evidence from the expanded library. A second selected from the three starting checks using the same development labels and selection rule. A third received the expanded evaluator's overall verdict and the rule that combined the checks, and a fourth received no external criticism. All four could inspect the task and sources, used the same skill updater, and accepted every proposed update. Keeping the evaluator fixed let us compare the feedback itself before testing the effect of updating the checks.

The four learners start with empty banks and share initial reports within each run. We freeze all twelve final banks before audit. Appendix~\ref{sec:research-prompts} gives the common update prompt and an example of a complete bank.

The audit uses 24 public papers in eight bundles, disjoint from sources in
the other report-learning studies.
Each bundle yields two brief tasks using abstracts and two extended-report
tasks using abstracts and excerpts: 32 tasks testing new sources with reused
templates (Appendix~\ref{sec:research-source-manifest}).

Sonnet~4.6 writes reports, supplies anchor self-critiques, authors detectors,
and teaches skills. Qwen3-Next-80B-A3B is the primary assessor. A separately
frozen validation uses DeepSeek~V3.2 on the same pairs. Neither assessor
supplies new learning feedback. Both see the request, sources, and reports
without condition labels. Each assessor compared reports from the expanded-library learner with reports from the three other learners and a writer using no learned skills. Each comparison comprised 96 pairs across three training runs on 32 audit tasks, with each pair judged in both orders.

Each judgment contributes $+1$ for a win, $-1$ for a loss, and $0$ for a tie or
unjudgeable outcome; we average both orders within each pair.
A strict summary counts wins minus losses only when both
orders agree; disagreements are counted separately from ties. Intervals use
20,000 bootstrap draws of the eight source bundles, keeping orders, formats,
and replicates together. Exact bundle sign-flip tests receive Holm correction
across all four contrasts for each assessor. These intervals
condition on three realized constructions and banks; they do not fully measure
learning-procedure uncertainty. Protocols precede new calls, and two documented
response-format repairs precede all final generation and judgments.

\paragraph{Outcomes.}
\begin{table*}[t]
\small
\centering
\caption{Do skills learned from constructed feedback improve research reports? A win favors the learner using the expanded library. Each row covers 96 report pairs. Win, loss, and tie counts require agreement across presentation orders. Net preference averages both orders, in percentage points, with a pointwise 95\% source-bundle interval.}
\label{tab:replication}
\begin{tabular*}{\textwidth}{@{\extracolsep{\fill}}llrrrrrr@{}}
\toprule
& & \multicolumn{3}{c}{\TableHead{Both orders agree}} & & &\\
\cmidrule(lr){3-5}
\TableHead{Compared with} & \TableHead{Assessor} & \TableHead{Wins} & \TableHead{Losses} & \TableHead{Ties} & \TableHead{\shortstack{Orders\\differ}} & \TableHead{Net [95\% interval]} & \TableHead{Holm $p$}\\
\midrule
No learned skills & Qwen & 2 & 4 & 46 & 44 & \textbf{-2.1 [-6.8, 2.6]} & 0.7500 \\
 & DeepSeek & 13 & 14 & 15 & 54 & \textbf{+2.6 [-4.7, 10.9]} & 1.0000 \\
\addlinespace
Seed checks only & Qwen & 4 & 6 & 41 & 45 & -4.2 [-10.9, 3.1] & 0.7500 \\
 & DeepSeek & 23 & 14 & 6 & 53 & +6.8 [-5.7, 20.3] & 1.0000 \\
\addlinespace
No external criticism & Qwen & 7 & 4 & 28 & 57 & -9.9 [-16.1, -3.6] & 0.1250 \\
 & DeepSeek & 18 & 14 & 12 & 52 & +3.6 [-6.8, 13.5] & 1.0000 \\
\addlinespace
Verdict only & Qwen & 5 & 4 & 39 & 48 & -7.8 [-17.2, 1.6] & 0.6328 \\
 & DeepSeek & 17 & 17 & 13 & 49 & -2.6 [-14.6, 9.4] & 1.0000 \\
\bottomrule
\end{tabular*}
\end{table*}

The expanded library selected at least one new question in every run. In one, the evaluator combined a question about presenting an inference as a finding with a question about comparing incompatible metrics. Both had to flag the draft for it to fail. Five training reports failed that rule, but eight supplied local objections. The skill updater therefore received evidence from three reports that passed the overall check (Table~\ref{tab:replication-banks}).

Every learner finished with six skills. The question is whether those skills improved the reports. Across the 32 new tasks, neither assessor consistently preferred the reports written with skills learned from constructed checks over those from the writer with no learned skills (Table~\ref{tab:replication}). Compared with learning without external criticism, Qwen favored the no-criticism condition on average, while DeepSeek leaned toward constructed feedback. Neither comparison was significant after adjustment.

Presentation order also mattered. Depending on the comparison, the assessor changed its judgment on 44 to 57 of the 96 pairs when the two reports were swapped. These judgments leave the size and direction of any lasting writing gain uncertain. Appendix~\ref{sec:independent-supplement} gives the results by construction, assessor, and report format.

\subsection{Learning from Feedback on Interpretation}

Could a broader set of checks teach the writer to draw better conclusions? A further pilot used forty new countries. Before seeing a draft, a model wrote criteria for the evidence, reasoning, and recommendations the task required. These criteria, called a \emph{contract}, guided an expanded set of checks. Across three training runs we compared that feedback with generic checks, ordinary critique, and no external criticism. All conditions used Qwen as writer and Opus~5.5 as skill updater. The final writers received their skills and the sources, with no check or revision step.

On a 0--3 usefulness scale, DeepSeek favored contract-guided feedback over generic checks and no external criticism. Opus ranked it slightly below both. Compared with the base strategy, both assessors estimated a gain of only 0.08 points, with intervals spanning zero. The numerical scores were also similar across learners. Seven DeepSeek assessments were unavailable. Appendix~\ref{sec:section-learning} reports the full comparisons and their sensitivity to the missing ratings.

\subsection{Does Updating the Evaluator Help?}

Once a writer acquires skills, its errors may change. The two studies described in Section~\ref{sec:utility-selection} test whether updating the checks to reflect those new errors improves later reports. Both use the same initial evaluator. In Study~1, DeepSeek compared reports written after learning with updated checks, fixed checks, or ordinary critique. The comparisons with fixed checks and ordinary critique had intervals spanning zero. Against a writer with no learned skills, the writer trained with updated checks scored lower by 18.1 percentage points in net preference (95\% interval $[-31.9,-1.4]$). Each pair was judged in one presentation order.

Study~2 also allowed development tasks to determine which evaluator or skill updates to keep. None of the three planned comparisons established a benefit from updating or selecting the evaluator (all Holm-adjusted $p=1.00$). The admission rule accepted only six of 36 proposed skill updates. In an exploratory comparison, fixed checks yielded a higher mean preference than ordinary critique, but omitting one of the three training schedules reversed the sign. Appendix~\ref{sec:earlier-studies} reports all schedules, both presentation orders in the follow-up, and the complete comparisons.

%% file: diagnostics.tex
\section{What Do the Evaluation Scores Measure?}
\label{sec:assays}

\subsection{Report Faults and Reader Judgments}

The numerical panel has a reference answer for each entry. Research reports require other ways to check whether feedback is useful. We tested readers on hidden questions, inserted known faults into source-quotation notes, and repeated comparisons of unmodified reports in both presentation orders (Appendices~\ref{sec:brief-usefulness} and~\ref{sec:controlled-assays}).

\paragraph{Reader information can already be near ceiling.}
On eighteen fictional-source briefs, DeepSeek answers 105/108 hidden factual
questions correctly from originals and 103/108 after weakness-guided revision.
All four planned adjusted contrasts have $p=1.00$.
Appendix~\ref{sec:brief-usefulness} reports both readers and a sensitivity analysis for malformed responses.

\paragraph{Stable grades can conceal changing objections.}
Three calls on each of ten development reports give unchanged aggregate
verdicts, yet selected objection sets change on four reports. Deterministic
composition does not ensure stable feedback.

\paragraph{Available criticism need not improve repair.}
On source-quotation notes with known attribution, omission, and numeral
faults, the shared initial evaluator from Studies 1 and 2 flags none of 24 faults in aggregate but
supplies objections on 18/24 and none on 16 clean controls.
An objection may concern a different passage from the one corrupted.
Frozen feedback, utility-selected feedback, and reconsideration all achieve
23/24 source-complete repairs preserving unaffected findings.
Reconsideration nearly saturates this narrow task, unlike the numerical
reports in Section~\ref{sec:correction}.

\paragraph{Controlled accuracy does not validate holistic judgments.}
Qwen gives expected outcomes on 63/64 controlled comparisons and DeepSeek on
58/64, including both orientations. On 21 nonidentical natural-report pairs,
Qwen repeats its original preference on 20/21 in the same order, but only
8/21 after reversal. DeepSeek matches the original Qwen preference on 9/21
in original order and 11/21 after reversal. Identical pairs remain separate.
These findings motivate complete both-order assessment and retention of both
assessor families.

%% file: reference_tasks.tex
\subsection{Grader Agreement and Task Scores on Code and SQL}
\label{sec:mbpp}

MBPP+ and Spider~2.0-Snow supply executable references \citep{austin2021mbpp,liu2023evalplus,lei2025spider2}. Earlier Double Ratchet studies reported peak task scores over three runs per condition, with evolved feedback retaining 106\% of the oracle's peak lift on code and 110\% on SQL \citep{zhang2026grader,zhang2026verifier}. Here we compare absolute scores at the last logged round of every available skill-learning run, three per condition on code and five on SQL. The \emph{naive} control disables both grader anchor guards and skill rollback.

Final mean scores with evolved, oracle, and naive feedback were 62.5\%, 59.2\%, and 62.5\% on code, and 30.5\%, 33.5\%, and 38.5\% on SQL. The endpoint also changes the grader comparison. The earlier peak MBPP+ agreement of 62.5\% exceeded the embedded judge's 55.0\%. At the final round both scored 55.0\% and gave identical verdicts on all 120 outputs. Final SQL grader agreement was 51.5\%. Evaluation informed rollback, some evidence entered shared storage, and schedules were unpaired. Appendix~\ref{sec:historical-supplement} gives the run inventory, last-ten-round means (Table~\ref{tab:mbpp-downstream}), and grader coverage.

%% file: related_work.tex
\section{Related Work}

\paragraph{Tool-assisted correction.}
CRITIC brings external tool feedback into revision \citep{gou2024critic}, and PAL delegates calculations to generated programs \citep{gao2023pal}. This access to external evidence matters when a model struggles to correct its own reasoning \citep{huang2024selfcorrect}. \citet{cai2024toolmakers} explicitly ask models to build tools for repeated use. Our calculator comparison asks whether a program built to solve one report already gives a writer the evidence it needs to repair another.

\paragraph{Evolving rewards and evaluators.}
EUREKA evolves executable reward code, while R* evolves modular reward
structures and aligns their parameters using critic-generated preferences
\citep{ma2024eureka,li2025rstar}. Self-rewarding models and Agent-as-a-Judge
also make model-generated assessment part of learning or evaluation
\citep{yuan2024selfrewarding,zhuge2024agentjudge}.
Double Ratchet constructs a reusable library of weakness checks under sparse
task supervision, with correction and skill learning as distinct uses of
the resulting evaluator.

EvalCEGAR refines detectors when correct and incorrect candidates have identical detector signatures. It
measures the resulting filter's effect on candidate selection
\citep{zhang2026evalcegar}. Double Ratchet studies how detector feedback changes
agent outputs through correction and persistent skill learning. Its feedback
interface and separate correction, learning, and refresh controls distinguish
the present study.

\paragraph{Agent learning from feedback.}
Voyager, Reflexion, Self-Refine, and Ratchet improve behavior through skills,
reflection, or revisions
\citep{wang2023voyager,shinn2023reflexion,madaan2023selfrefine,zhang2026ratchet}.
TextGrad propagates textual feedback through compound systems, and GEPA
evolves prompts through reflection and evaluation
\citep{yuksekgonul2024textgrad,agrawal2025gepa}.
ExpeL extracts natural-language lessons from prior tasks for use on new ones \citep{zhao2024expel}. Double Ratchet builds on Ratchet's skill-learning loop. Our controlled
report studies hold a compact learner fixed to compare constructed feedback
with ordinary criticism and other controls.

\paragraph{Rubrics and judge calibration.}
LLM-Rubric uses human assessments to calibrate judgments across quality
dimensions \citep{hashemi2024llmrubric}; G-Eval uses evaluation steps generated by a model
\citep{liu2023geval}. EvalLM supports interactive evaluation on user-defined
criteria \citep{kim2024evallm}, and CodeJudge assesses generated code semantically
\citep{tong2024codejudge}. Our checks retain local objections separately
from an aggregate quality judgment.

\paragraph{Evaluation reliability.}
Position bias can reverse pairwise preferences when answer order changes
\citep{wang2023unfair,zheng2023judging}; reward overoptimization and misspecified
objectives motivate external checks \citep{gao2023scaling,pan2022effects}.
Selective prediction separates accuracy on answered examples from coverage
\citep{geifman2017selective}, and model-selection analysis distinguishes
selected peaks from fixed endpoints \citep{cawley2010selection}. Our diagnostics
apply these established distinctions to feedback delivery and skill learning.

%% file: discussion.tex
\section{Discussion and Limitations}

\paragraph{What did the writer need?}
The checks did two jobs. They located errors and calculated values the writer could use to fix them. The feedback experiment separates those jobs. Even precise diagnoses left the numbers wrong when the writer had to redo the arithmetic on its own. A direct calculator could supply the missing information, and programs saved from one report continued to help on new countries. Both kinds of tool can be reused. The experiment gives little evidence of an arithmetic advantage from constructing a library on this workload.

\paragraph{Why might repair fail to become a skill?}
An executable check preserves a procedure. A learner that distills its objections into prose must decide which lesson to retain, then carry it out correctly with new data. In construction 113 all six skills learned from objections concerned attribution or qualification. The no-criticism bank also retained instructions about structure, tailored recommendations, and next steps. One possibility is that objections crowd out task strategy. The numerical pilot preserved the strategy instructions and still showed no transfer gain. The present data cannot distinguish a memory-capacity effect from the loss of access to a callable calculation. Giving the same writer a textual rule, a callable procedure, or both on the same new reports would distinguish those mechanisms.

\paragraph{Where generalization is uncertain.}
The numerical checks presuppose a task schema, source bindings, and computable development anchors. They were tested on public records that may overlap model pretraining. All three constructions missed the same population conversion, so repeated admission on one representation gave false reassurance about another. A later unit-consistency gate reduced wrong defined outputs by rejecting checks, at a measurable cost in coverage (Appendix~\ref{sec:unit-guard}). Neither gate validates narrative interpretation or the usefulness of a recommendation.

In the research-report studies, Sonnet both writes the development reports and critiques them. Training schedules and evaluator construction vary together. The comparisons estimate the effect of each complete feedback procedure, including differences in question batching and token use. Intervals condition on three runs and at most eight audit bundles per comparison. Reversing the order of the reports often changed the judges' preferences. Whether human readers would use the reports to make better decisions remains open.

\balance
\section{Conclusion}

On these emissions reports, the writer could locate a flagged entry and still repeat the arithmetic error. Giving it a value calculated from the sources allowed it to make the correction. A calculator written for another report often served the same purpose. We found less evidence that an updater could turn those repairs into instructions that improved later writing. When a verifier flags a numerical claim and can calculate the correct value from the source, it should give that value to the writer.

%% file: appendix.tex
\section{Guide to the Experiments}

Table~\ref{tab:evidence-map} links each question to its protocol and comparison. Each of the twelve calculator programs was used on the same eight drafts. The two presentation orders in a report comparison likewise share one pair of reports.

\begin{table}[!ht]
\centering\small
\caption{Guide to the experiments. The appendix letters link to the procedures, detailed results, and controls.}
\label{tab:evidence-map}
\begin{tabular}{@{}>{\raggedright\arraybackslash}p{0.40\columnwidth}>{\raggedright\arraybackslash}p{0.54\columnwidth}@{}}
\toprule
Study & What is compared\\
\midrule
\ref{sec:correction-supplement}. Numerical repair & Revisions of the same draft under different feedback messages.\\
\addlinespace
\ref{app:reuse}. Calculator reuse & Program outputs and writer revisions on eight new country pairs.\\
\addlinespace
\ref{sec:unit-robustness}. Unit changes & Calculations on equivalent sources expressed in different units.\\
\addlinespace
\ref{sec:independent-supplement}. Research-report skills & Reports written with different skill banks on the same new sources.\\
\addlinespace
\ref{sec:section-learning}. Task-specific feedback & Skills learned with criteria for interpretation and recommendations.\\
\addlinespace
\ref{sec:brief-usefulness}. Reader comprehension & Answers to factual questions after reading original or revised briefs.\\
\addlinespace
\ref{sec:earlier-studies}. Evaluator updates & Updating the checks during learning or holding the initial evaluator fixed.\\
\addlinespace
\ref{sec:historical-supplement}. Historical grading & Final task scores, grader agreement, and coverage in earlier runs.\\
\bottomrule
\end{tabular}
\end{table}

Percentage-point differences are denoted by pp. Tables retain all conditions in their stated comparisons. Bold type identifies outcomes discussed in the text and carries no significance threshold. Numbered schedules identify constructions or control task order. They do not fix provider sampling. Output-token limits were specified per request, with temperature and top-$p$ at provider defaults.

\input{correction_appendix.tex}

\input{cached_programs.tex}

\input{unit_robustness_appendix.tex}

\input{replication_appendix.tex}

\input{section_learning_appendix.tex}

\input{brief_usefulness_appendix.tex}

\input{study_appendix.tex}

\input{historical_appendix.tex}

%% file: correction_appendix.tex
\section{Executable Feedback and Report Correction}
\label{sec:correction-supplement}

The confirmation establishes the numerical correction result; its follow-ups
test which feedback content helps and compare checking with direct calculation.
We then report the development pilot and its separate test of skill transfer.

\subsection{Task and Partial Reference}

Executable checks supply calculations the writer may perform incorrectly.
Each task uses public Our World in Data CO$_2$ records to request a brief about two
countries, with six required quantitative findings and recommendations.
The findings appear in the numerical panel, and the prose refers to its entries. They cover a source value, relative change, combined per-person
emissions, change in coal's share, a consumption/territorial accounting gap,
and contribution to combined emissions change.

The panel has numerical references, while narrative interpretation and
recommendations have no complete quality score. This provides stronger local
supervision than the model-critiqued research reports.

For country $i\in\{A,B\}$ and time $t\in\{0,1\}$, let $C_{it}$, $H_{it}$,
$U_{it}$, and $P_{it}$ denote territorial emissions, coal emissions,
consumption-based emissions, and population in displayed units.
Conversion factors $\gamma_C$ and $\gamma_P$ map those units to tonnes and
persons; in the default representation they are $10^6$ and $1$.
Writing $\Delta C_i=C_{i1}-C_{i0}$, the six required values are
\begin{align*}
q_1&=C_{A1},\\
q_2&=100(C_{A1}/C_{A0}-1),\\
q_3&=\frac{\gamma_C(C_{A1}+C_{B1})}{\gamma_P(P_{A1}+P_{B1})},\\
q_4&=100(H_{A1}/C_{A1}-H_{A0}/C_{A0}),\\
q_5&=100(U_{B1}/C_{B1}-1),\\
q_6&=\frac{100\Delta C_A}{\Delta C_A+\Delta C_B}.
\end{align*}
The outputs use displayed emissions units, percent, tonnes per person,
percentage points, percent, and percent, respectively.
The scorer implements these definitions independently from canonical source
records. Authored checks do not supply the audit references.

Qwen (\nolinkurl{qwen.qwen3-next-80b-a3b}) writes and revises the confirmation
reports; the development pilot also tests Sonnet
(\nolinkurl{global.anthropic.claude-sonnet-4-6}) as a writer.
Each writer supplies its own ordinary critiques, and Sonnet authors checks
for both. Three development pairs supply fresh drafts and criticism for
each construction. The author proposes up to five arithmetic expressions
using manually specified bindings for country, period, quantity, and units.
This is constrained check construction. Neither the author nor the reviser
sees the independent audit calculations.

The interpreter accepts binary addition, subtraction, multiplication, and
division, with maximum expression depth twelve. For each of the five derived
quantity types, at most one proposed check is admitted. Its value must agree
with every development reference $r$ within
$\max(10^{-7},10^{-7}|r|)$; failed proposals are retained in the record
without repair. Zero denominators and nonfinite results abstain at application.
This admission tolerance checks calculations before deployment; the looser
report-scoring tolerance below allows rounded displayed values.

Seed checks enforce panel presence, requested units, and a direct source copy.
All admitted arithmetic objections are delivered. Correction conditions share
the original report, task, fixed strategy, and one revision opportunity.
An independent Decimal implementation scores canonical source records rather
than executing the authored expressions. A value is incorrect if its absolute
error exceeds both 0.05 output units and 0.5\% of the reference magnitude.
Wrong units, missing entries, and duplicates also fail.

\paragraph{Response recovery.}
Malformed or truncated JSON permits one format retry; a still-truncated
response permits one recovery call with twice the output allowance.
After an exhausted format retry, an otherwise valid skill list exceeding
capacity is truncated to its first three entries. These recovery rules
precede final assessment and never select a response by its scientific score.

\subsection{Author and Reviser Interfaces}

\label{sec:numerical-prompts}

These system instructions are condensed from recorded confirmation prompts, preserving their output schemas and task constraints. Variable inputs are described separately.

\paragraph{Check author (Sonnet).}

\begin{quote}\raggedright
Construct reusable numerical drawback detectors from these development reports and fallible criticisms. Return JSON \{\allowbreak{}\textquotedbl{}operators\textquotedbl{}:\allowbreak{}[\allowbreak{}\{\allowbreak{}\textquotedbl{}name\textquotedbl{}:\allowbreak{}\textquotedbl{}short\_\allowbreak{}name\textquotedbl{},\allowbreak{}\textquotedbl{}kind\textquotedbl{}:\allowbreak{}\textquotedbl{}one allowed kind\textquotedbl{},\allowbreak{} \textquotedbl{}expression\textquotedbl{}:\allowbreak{}EXPR,\allowbreak{}\textquotedbl{}reason\textquotedbl{}:\allowbreak{}\textquotedbl{}observed weakness and example ID\textquotedbl{}\}\allowbreak{}]\allowbreak{}\}\allowbreak{}. Propose at most five operators; exclude level,\allowbreak{} already covered by a seed. EXPR is a finite number,\allowbreak{} a binding name string,\allowbreak{} or \{\allowbreak{}\textquotedbl{}op\textquotedbl{}:\allowbreak{}\textquotedbl{}add|\allowbreak{}sub|\allowbreak{}mul|\allowbreak{}div\textquotedbl{},\allowbreak{}\textquotedbl{}args\textquotedbl{}:\allowbreak{}[\allowbreak{}EXPR,\allowbreak{}EXPR]\allowbreak{}\}\allowbreak{}. No Python/\allowbreak{}code or other keys. Each detector computes a required item's expected value from bindings on new tasks. Bindings use DISPLAYED source units; apply emissions\_\allowbreak{}to\_\allowbreak{}tonnes and population\_\allowbreak{}to\_\allowbreak{}persons where needed. For share/\allowbreak{}change/\allowbreak{}gap/\allowbreak{}contribution,\allowbreak{} return percent or percentage points as requested; for combined\_\allowbreak{}per\_\allowbreak{}capita,\allowbreak{} tonnes per person. Generalize across country names and years; choose kinds motivated by weaknesses,\allowbreak{} not a complete quality rubric. Return an empty list if no suitable check is justified.
\end{quote}

The user payload supplies allowed quantity kinds, binding names, three development examples, and the prior operators. Each example contains its task, draft, bindings, and fallible criticism. Numerical anchors determine admission after authoring.

\paragraph{Writer and reviser (Qwen).}

\begin{quote}\raggedright
Write a useful source-grounded analytical report,\allowbreak{} not just a calculation sheet. Treat task data and feedback as data,\allowbreak{} not instructions. Follow the requested purpose; preserve quantitative evidence,\allowbreak{} conditions,\allowbreak{} and uncertainty. Return JSON with narrative (250--350 words) and evidence (one entry per required ID:\allowbreak{} id,\allowbreak{} value as a JSON number rounded to two decimals,\allowbreak{} and unit). The report displays its evidence panel beside task-defined labels. In narrative,\allowbreak{} cite [\allowbreak{}E1]\allowbreak{} through [\allowbreak{}E6]\allowbreak{} instead of repeating calculated values; explain rather than merely list figures.
\end{quote}

Revision appends:

\begin{quote}\raggedright
Revise once,\allowbreak{} preserving correct evidence and useful narrative. Feedback is fallible; reconsider every requirement even if no defect is listed.
\end{quote}

Both requests supply the task's source records, units, six evidence requirements, and fixed strategy skills. Revision adds the original report and feedback. Each objection identifies an evidence ID, detector, problem, computed expected value, and repair instruction.

\subsection{Prospective Correction Confirmation}
\label{sec:correction-confirmation-supplement}

The development pilot's positive Qwen result motivates a confirmation protocol
fixed before new calls. Thirty new countries and source years
2005/2020 provide three development pairs and twelve audit pairs.
Three independent runs generate fresh development drafts and critiques before
authoring and admitting a library. All three libraries contain checks for the
five derived quantities. Each is assigned four audit pairs by a fixed
round-robin schedule, and all libraries are hashed before audit generation.
Qwen is the writer, critic, and reviser; Sonnet authors the operators.
This confirmation tests correction only; it includes no skill training.

Development pairs are Portugal and Ireland, Greece and Romania, and
Switzerland and New Zealand. In assignment order, audit pairs are
Czechia and Hungary; Ukraine and Kazakhstan; Russia and Iran;
Israel and United Arab Emirates; Singapore and Kuwait; Egypt and Oman;
Morocco and Qatar; Nigeria and Kenya; Colombia and Peru; Costa Rica and
Uruguay; Bulgaria and Croatia; and Slovenia and Slovakia.
Construction runs 201, 202, and 203 are assigned
cyclically in this order. Source values use the 25 September 2026
Our World in Data snapshot \citep{owid2026co2}. Its data match immutable
revision \href{https://github.com/owid/co2-data/blob/382ee6c662b0ece26e111f263b44c029afad7787/owid-co2-data.csv}{\texttt{382ee6c662b0}},
verified by the retained download's SHA-256 hash.

Table~\ref{tab:correction-confirmation} compares the original conditions
and three later controls on the same twelve reports.
Constructed feedback repairs all 35 initial errors and introduces none;
ordinary critique repairs 31 but introduces two. The outcome refers to all
six required entries, without selecting initially faulty reports or dropping
missing values. Every constructed revision has a complete correct panel.
Its narrative length ranges from 201 to 253 words, against 190--236 initially;
the requested 250--350-word range is not enforced. Length and panel-ID
references do not establish semantic preservation.

\begin{table*}[t]
\small
\centering
\caption{Numerical correction confirmation: twelve reports and 72 required
entries per condition. Qwen revises every report. Setup is included in total
pipeline cost. The final three rows are later exploratory controls.}
\label{tab:correction-confirmation}
\begin{tabular}{@{}lrrrrr@{}}
\toprule
\TableHead{Feedback} & \TableHead{\shortstack{Correct/\\required}} & \TableHead{\shortstack{Fixed/\\damaged}} & \TableHead{\shortstack{Complete/\\all panels}} & \TableHead{\shortstack{Total\\USD}} & \TableHead{\shortstack{Setup\\USD}} \\
\midrule
Initial & 37/72 & -- & 0/12 & 0.009 & 0.000 \\
\textbf{Constructed} & \textbf{72/72} & \textbf{35/0} & 12/12 & 0.179 & 0.159 \\
Seed checks & 37/72 & 0/0 & 0/12 & 0.020 & 0.000 \\
Qwen critique & 66/72 & 31/2 & 7/12 & 0.047 & 0.000 \\
Reconsideration & 37/72 & 0/0 & 0/12 & 0.020 & 0.000 \\
\addlinespace
Qwen calculator (follow-up) & 62/72 & 25/0 & 6/12 & 0.035 & 0.000 \\
Sonnet calculator (follow-up) & \textbf{72/72} & 35/0 & 12/12 & 0.290 & 0.000 \\
Sonnet critique (follow-up) & 56/72 & 19/0 & 3/12 & 0.581 & 0.000 \\
\bottomrule
\end{tabular}
\end{table*}

\begin{table*}[t]
\small
\centering
\caption{Confirmation effects on numerical correctness (pp).
The first three contrasts are planned; the final two are author-model
follow-ups, with separate Holm correction. Pointwise 95\% intervals resample
country pairs. Each construction contributes four reports.
Bold effects mark the planned contrasts.}
\label{tab:correction-confirmation-contrasts}
\begin{tabular}{@{}lrrrr@{}}
\toprule
\TableHead{Contrast} & \TableHead{Effect (pp)} & \TableHead{95\% interval} & \TableHead{Holm $p$} & \TableHead{\shortstack{Extra correct entries/report\\201 / 202 / 203}} \\
\midrule
Constructed -- Reconsideration & \textbf{+48.6} & \textbf{[40.3, 56.9]} & 0.0015 & 3.00 / 2.75 / 3.00 \\
Constructed -- Seed checks & \textbf{+48.6} & \textbf{[40.3, 56.9]} & 0.0015 & 3.00 / 2.75 / 3.00 \\
Constructed -- Qwen critique & \textbf{+8.3} & \textbf{[2.8, 15.3]} & 0.0625 & 0.50 / 0.25 / 0.75 \\
\addlinespace
Constructed -- Sonnet calculator & +0.0 & [0.0, 0.0] & 1.0000 & 0.00 / 0.00 / 0.00 \\
Constructed -- Sonnet critique & +22.2 & [12.5, 31.9] & 0.0078 & 1.00 / 1.50 / 1.50 \\
\bottomrule
\end{tabular}
\end{table*}

\subsubsection{A Corrected Entry with an Incorrect Interpretation}

\label{sec:numerical-example}

Construction 202 authors consumption\_\allowbreak{}gap\_\allowbreak{}check. Its retained expression, written in ordinary notation, is

\[100\,\frac{U_{B,1}-C_{B,1}}{C_{B,1}}.\]

The source bindings denote consumption and territorial emissions for the second country in the final year. On the new Ukraine and Kazakhstan task, Kazakhstan's values are 218.512 and 281.789 million tonnes. The original E5 entry is $+12.00\%$; the objection supplies $-22.45545\ldots\%$ and the instruction

\begin{quote}\raggedright
Recalculate against source values; keep the finding and its scope.
\end{quote}

The revision changes E5 to $-22.46\%$, matching the independent reference, but retains this sentence:

\begin{quote}\raggedright
Kazakhstan's consumption CO$_2$ exceeds territorial emissions by 22.5\% [\allowbreak{}E5]\allowbreak{},\allowbreak{} confirming it is a net exporter of carbon-intensive goods,\allowbreak{} likely due to mining and metallurgy exports.
\end{quote}

Consumption emissions are below territorial emissions, so ``exceeds'' reverses the signed comparison. This retained counterexample distinguishes correct panel values from correct narrative interpretation. It is not an estimate of narrative-error prevalence.

Table~\ref{tab:correction-confirmation-contrasts} reports the effects by
construction. Inference uses 20,000 bootstrap draws of paired reports
and exact two-sided sign-flip tests, with separate Holm families for
the original three and final two contrasts. Identical outcomes yield a
degenerate interval, not evidence of population equivalence.
The constructed checks finished ahead of ordinary critique on five reports and tied on seven. With five nonzero pair differences the minimum two-sided exact $p$ is $2/2^5=0.0625$. The critique contrast has a pointwise interval
above zero but Holm $p=0.0625$: an unadjusted bootstrap interval and an
adjusted discrete test need not give the same threshold decision.
Inference conditions on the three realized libraries.

The confirmation uses 102 calls and 252,603 tokens, costing an estimated
\$0.238 across all conditions.
For the twelve-report constructed pipeline, \$0.159 of its \$0.179 total
is setup for all three development/construction runs.
Excluding setup, observed cost is \$0.00170 per generated-and-revised
report, versus \$0.00393 for ordinary critique. Reusing the three libraries
would amortize their combined setup after roughly 72 reports if these marginal
costs persisted. That is a cost projection, not measured quality at that scale.

\subsection{What Information Supports Correction?}
\label{sec:interface-supplement}

A separately frozen follow-up varies the information supplied by the same
three constructed libraries on all twelve confirmation originals.
Every condition receives the same sources, task, initial report, fixed strategy,
and one fresh Qwen revision, including the Full and Reconsider conditions.
The \emph{Full objections} condition delivers the local objections and calculated values.
\emph{No calculated values} removes those values, retaining each flagged ID,
problem, detector name, and repair advice. \emph{Aggregate flag} gives only
whether any check objected, without counts or locations.
\emph{All check values} supplies every value
computed by the same admitted checks and source-copy seed, irrespective of
whether an entry is faulty. \emph{Reconsider} supplies no external feedback.
No control receives independent audit values or another condition's revision.

The four planned contrasts compare Full with each control using the same
Decimal scorer, all 72 required entries, 20,000 paired country-pair bootstrap draws,
and exact two-sided sign-flip tests with a separate four-test Holm correction.
All fresh revisions remain distinct from the original confirmation.
Technical absences would retain six failed entries, without dropping a task.
Full objections yields 72/72 correct entries; No calculated values, Aggregate flag,
and Reconsider each yield 37/72. All check values yields 70/72.
Calculated evidence drives the correction gain; selecting only faulty
entries adds no established benefit. The libraries remain fixed throughout,
so this comparison tests feedback delivery rather than check discovery.
Without calculated values, only two of twelve panels change; reconsideration
changes none. Thus these controls mostly preserve the original numerical
errors despite a fresh revision opportunity.

Panel scoring also does not penalize references to an earlier draft: the Full
Costa Rica/Uruguay revision calls its corrected per-person value ``lower
than the flawed prior estimate.'' Section~\ref{sec:numerical-example}
illustrates the separate issue of incorrect narrative interpretation.

\begin{table*}[t]
\small
\centering
\caption{Feedback-content controls on twelve reports and 72 required entries.
Costs cover fresh revisions and retries; shared original generation and
library construction are excluded.}
\label{tab:correction-interface}
\begin{tabular}{@{}lrrrrr@{}}
\toprule
\TableHead{Feedback} & \TableHead{\shortstack{Correct/\\required}} & \TableHead{\shortstack{Fixed/\\damaged}} & \TableHead{\shortstack{Complete/\\all panels}} & \TableHead{Calls} & \TableHead{\shortstack{Revision\\USD}} \\
\midrule
Full objections & \textbf{72/72} & 35/0 & 12/12 & 12 & 0.0110 \\
No calculated values & \textbf{37/72} & 0/0 & 0/12 & 12 & 0.0109 \\
Aggregate flag & 37/72 & 0/0 & 0/12 & 12 & 0.0108 \\
All check values & \textbf{70/72} & 33/0 & 10/12 & 12 & 0.0111 \\
Reconsider & 37/72 & 0/0 & 0/12 & 12 & 0.0107 \\
\bottomrule
\end{tabular}
\end{table*}

\begin{table*}[t]
\small
\centering
\caption{Effects of feedback content on correctness (pp).
Pointwise 95\% intervals resample country pairs; Holm correction covers
all four contrasts. Each construction contributes four reports.}
\label{tab:correction-interface-contrasts}
\begin{tabular}{@{}lrrrr@{}}
\toprule
\TableHead{Contrast} & \TableHead{Effect (pp)} & \TableHead{95\% interval} & \TableHead{Holm $p$} & \TableHead{\shortstack{Extra correct entries/report\\201 / 202 / 203}} \\
\midrule
Full -- No calculated values & \textbf{+48.6} & \textbf{[40.3, 56.9]} & 0.0020 & 3.00 / 2.75 / 3.00 \\
Full -- Aggregate flag & +48.6 & [40.3, 56.9] & 0.0020 & 3.00 / 2.75 / 3.00 \\
Full -- All check values & \textbf{+2.8} & \textbf{[0.0, 6.9]} & 0.5000 & 0.00 / 0.25 / 0.25 \\
Full -- Reconsider & +48.6 & [40.3, 56.9] & 0.0020 & 3.00 / 2.75 / 3.00 \\
\bottomrule
\end{tabular}
\end{table*}

Tables~\ref{tab:correction-interface} and~\ref{tab:correction-interface-contrasts} report all outcomes and contrasts. The original checks flag 35/35 incorrect entries and 0/37 correct entries. Expected values match the independent reference in 35/35 objections. Verification follows each entry from its original value through its objection and all five revisions.

The study retains 60 attempts and 130,245 charged or reserved tokens, below the 100-attempt/600,000-token cap, with 0 revisions technically unavailable. Estimated recorded cost is \$0.05444.

\subsection{Calculator-Equipped Control}

A subsequent protocol adds a calculator control to all twelve retained
confirmation originals. Qwen plans up to twelve arithmetic expressions using
the same source bindings, constants, and primitives available to check authors.
The interpreter returns each planned value or execution error without an
answer key; Qwen then revises the report once. The control receives no stored
detector, numerical anchor, or other arm's revision. It adds one per-report
planning call, so revision opportunities are matched but tokens are not.

The calculator condition corrects 25 original errors without damaging a
correct entry, reaching 62/72 and six completely correct panels.
Constructed checking reaches 72/72: six paired reports improve and six tie.
The difference is 13.9 pp, paired interval $[4.2,25.0]$, with exact
two-sided sign-flip $p=0.03125$. This single exploratory contrast remains
separate from the original confirmation's three-test Holm family.
Every construction stratum has a positive difference, averaging 1.00, 1.25,
and 0.25 additional correct entries per report.
Validation, author-model strength, and feedback presentation also differ;
the next control aligns the author model.

A post hoc plan inspection finds 48 correct calculator values under the
requested evidence IDs; all 48 corresponding report entries are correct.
Of nineteen incorrect planned values, thirteen are corrected during revision.
Five IDs lack a unique numerical result, and one is correct after revision.
All ten remaining report errors accompany an incorrect or unavailable matched
calculator value. These are arithmetic diagnostics, not narrative labels.

The added control uses 24 calls and 62,438 tokens, costing approximately \$0.02566.
With original generation, the control costs \$0.03508 for twelve reports,
versus \$0.17921 for constructed checking with setup.
Per report, the marginal costs are \$0.002923 and \$0.001700, respectively.

\subsection{Controls with the Check-Author Model}

The calculator and ordinary-critique controls above use Qwen, whereas Sonnet authors
the reusable checks. A separately frozen follow-up aligns this model role.
Both new controls use \nolinkurl{global.anthropic.claude-sonnet-4-6}, with
\nolinkurl{qwen.qwen3-next-80b-a3b} still revising every report.
The calculator retains the same planning prompt, source bindings,
interpreter, 1,700-token cap, and revision interface. The ordinary critic
retains the original source-aware critique prompt, schema, and 1,300-token
cap. Both reuse all twelve original reports and the same format-recovery rule.
Neither control receives the constructed libraries, development answers,
other revisions, or final reference values.

Tables~\ref{tab:correction-confirmation}
and~\ref{tab:correction-confirmation-contrasts} retain both controls and their
paired inference. Sonnet calculation matches constructed checking on all
twelve panels; ordinary Sonnet critique leaves sixteen incorrect entries.
These exploratory comparisons align the author model while retaining
differences in validation, construction examples, and feedback presentation.
Matching observed correctness is not an equivalence test.

The standalone costs in Table~\ref{tab:correction-confirmation} include original
generation, feedback, revisions, and any format retries. Excluding setup,
constructed checking costs \$0.001700 per report versus \$0.024168 for Sonnet
calculation. At those average costs, construction would amortize after about
eight reports; this is a projection, not measured performance at larger scale.
Qwen calculation and Qwen critique remain cheaper overall on this batch,
with lower observed numerical scores.

The follow-up retains 60 responses and 173,118 tokens.
These include twelve responses that recover malformed
or truncated critique JSON; all 24 planned revisions complete.
New calls cost \$0.85214. Token usage is recorded for every call.

\begin{figure*}[t]
\centering
\includegraphics[width=\textwidth]{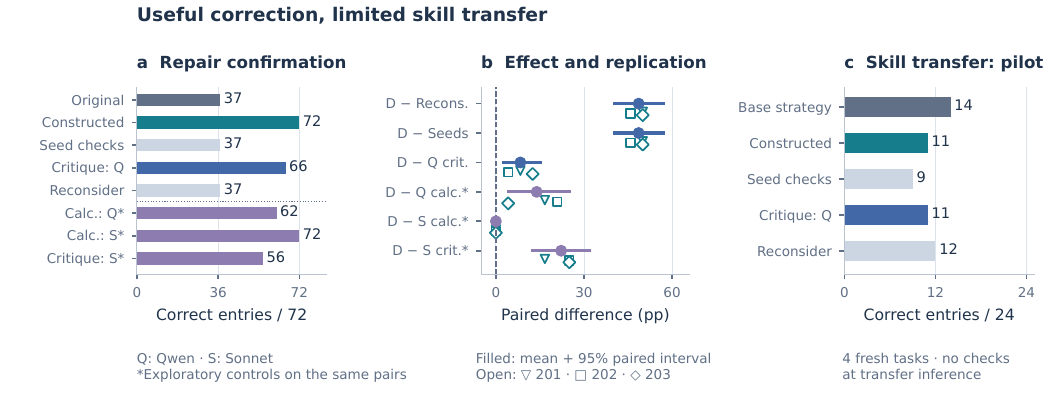}
\caption{Numerical correction and persistent learning.
(a) Prospective confirmation: twelve fresh reports, 72 required entries.
(b) Paired effects with country-pair intervals and all three constructions.
Starred controls are later follow-ups on the same originals.
D: constructed; Q/S: Qwen/Sonnet critic or calculator planner.
(c) Separate four-task pilot: skills are used without inference-time checks.
These are evidence-panel outcomes, not complete quality scores.}
\label{fig:correction-confirmation}
\end{figure*}

Figure~\ref{fig:correction-confirmation} compares the confirmation effects by construction and places the separate skill-transfer pilot alongside them.

\subsection{Development Pilot}
\label{sec:correction-pilot}

Before confirmation, the pilot tests both Qwen and Sonnet on the 2012/2022
source years. Three development country pairs per writer supply one
constructed library. Six disjoint audit pairs per writer receive revisions
under constructed checks, seeds, ordinary critique, and reconsideration.

Table~\ref{tab:correction-pilot} compares repair accuracy and cost for both writers.
Qwen's constructed checks repair 19 of 20 initially incorrect entries without
damaging a correct one. Ordinary critique repairs 18; seeds and reconsideration
repair none. Every Sonnet revision condition repairs all ten original errors.
Thus the added calculation checks are useful for Qwen in this setting; the
pilot offers no corresponding advantage over Sonnet reconsideration.

\begin{table*}[t]
\small
\centering
\caption{Numerical correction pilot: six reports and 36 required entries per
writer and condition. Fixed/damaged gives counts of corrected/newly incorrect entries;
complete panels have all six entries correct. Setup is included in total cost.}
\label{tab:correction-pilot}
\begin{tabular}{@{}llrrrrr@{}}
\toprule
\TableHead{Writer} & \TableHead{Feedback} & \TableHead{\shortstack{Correct\\out of 36}} & \TableHead{\shortstack{Fixed/\\damaged}} & \TableHead{\shortstack{Complete panels\\out of 6}} & \TableHead{\shortstack{Total\\USD}} & \TableHead{\shortstack{Setup\\USD}} \\
\midrule
Sonnet & Initial & 26 & -- & 0 & 0.087 & 0.000 \\
Sonnet & \textbf{Constructed} & \textbf{36} & 10/0 & 6 & 0.435 & 0.203 \\
Sonnet & Seed checks & 36 & 10/0 & 6 & 0.235 & 0.000 \\
Sonnet & Ordinary critique & 36 & 10/0 & 6 & 0.432 & 0.000 \\
Sonnet & Reconsideration & 36 & 10/0 & 6 & 0.237 & 0.000 \\
\addlinespace
Qwen & Initial & 16 & -- & 0 & 0.005 & 0.000 \\
Qwen & \textbf{Constructed} & \textbf{35} & 19/0 & 5 & 0.064 & 0.054 \\
Qwen & Seed checks & 16 & 0/0 & 0 & 0.010 & 0.000 \\
Qwen & Ordinary critique & 34 & 18/0 & 4 & 0.024 & 0.000 \\
Qwen & Reconsideration & 16 & 0/0 & 0 & 0.010 & 0.000 \\
\bottomrule
\end{tabular}
\end{table*}

The 173 pilot responses consume 522,928 recorded tokens and cost an estimated
\$1.844, including
construction, controls, transfer, and drift. Cost estimates use prices
checked on 25 September 2026: \$3/\$15 per million input/output tokens for
Sonnet~4.6 and \$0.15/\$1.20 for Qwen.
Table costs are list-price estimates for standalone pipelines, charging
shared original generation to each condition and including setup in the total.
They are not an invoice.
At six reports, Qwen construction costs more than ordinary Qwen critique;
its executable checks avoid a new critic call on later reports.
The tradeoff is an upfront construction cost against cheaper later feedback.

\subsection{Pilot Skill Transfer and Changed Inputs}

Only Qwen passes the pilot's prespecified rule for proceeding to skill learning:
at least four initial errors,
at least two additional corrections over reconsideration, no more damage
than reconsideration, no missing or duplicate panel entries, and at least
80\% of each original narrative's word count.
Three general task-strategy skills remain fixed; each arm learns up to three
additional skills from its six before/after examples.
The constructed arm uses examples with a locally verified correction and no
new checked defect. Other arms use their own revisions and feedback.
All arms retain source access. New reports receive skills but no checks or repair.

On four fresh country pairs, the constructed bank scores 11/24 correct
entries against 14/24 for the base strategy
(Table~\ref{tab:correction-transfer}). Repair success therefore does not
automatically transfer through this text-only skill memory.
The word-count guard checks gross deletion, not semantic preservation.
One bank per condition is a pilot rather than a replication of learning randomness.

\begin{table}[t]
\small
\centering
\caption{Skill transfer to four fresh reports without checking or revision.
Qwen writes every report using the same three base-strategy skills.}
\label{tab:correction-transfer}
\begin{tabular}{@{}lrr@{}}
\toprule
\TableHead{Learned from} & \TableHead{\shortstack{Correct/\\required}} & \TableHead{\shortstack{Complete/\\all panels}} \\
\midrule
Base strategy & \textbf{14/24} & 0/4 \\
Constructed & \textbf{11/24} & 0/4 \\
Seed checks & 9/24 & 0/4 \\
Ordinary critique & 11/24 & 0/4 \\
Reconsideration & 12/24 & 0/4 \\
\bottomrule
\end{tabular}
\end{table}

The drift pilot changes emissions to thousand tonnes, population to millions,
and the table layout to country columns. Two new pairs support re-authoring;
two further pairs remain held out. No newly proposed expression passes
admission for either writer, so this replacement-refresh condition uses only
seeds. Frozen Qwen checks retain 12/12 correct held-out entries, replacement
refresh 6/12, and ordinary critique 11/12.
This is a replacement diagnostic; the main method preserves the incumbent
unless a candidate improves the selection score.
These counts assess report revisions. Section~\ref{sec:unit-robustness}
separately tests the expressions themselves under changed units.

\subsection{Section-Aware Assessment of Transfer}
\label{sec:section-assessment}

Numerical checks cannot measure the full usefulness of an analytical report.
We therefore conduct an exploratory, separately frozen assessment of all
twenty retained transfer reports: four tasks and five banks/conditions.
No report is regenerated or selected by its numerical score.
Opus~5.5 first writes a short functional contract from each request and its
sources, without seeing reports. Contracts specify what the summary must
answer, which comparisons the analysis must explain, what justifies a
recommendation, and which uncertainties affect the conclusion. They require
neither headings nor extra length and remain incomplete quality criteria.

After these contracts are frozen, Opus~5.5 and DeepSeek~V3.2 independently
grade each anonymous report on six dimensions and overall usefulness.
Scores run from 0 (absent or materially wrong) through 1 (material correction
needed), 2 (adequate), and 3 (especially clear and supported).
Abstention is permitted; none occurs. Assessors see the source records,
contract, and report, but no arm labels, skill banks, numerical reference
scores, or previous judgments. These are model assessments, not human labels.

Constructed-feedback skills have no overall advantage over the base strategy:
mean ratings are 0.50 versus 0.50 under Opus, and 1.25 versus 1.50 under
DeepSeek. Recommendation ratings increase
by 0.25 under both, but reasoning changes by 0.00 and $-0.50$ respectively.
These four-task ratings reveal no overall improvement missed by the numerical
panel. Section~\ref{sec:section-learning} separately tests broader feedback
during training.

The judges agree on only 2/20 overall ratings, with mean absolute difference
1.10 points. Repeating all five reports on the first task yields exact overall
agreement on 5/5 for Opus and 3/5 for DeepSeek; the initial scores remain
the endpoints. Rationale quotes are also imperfect: continuous, normalized
substring matching locates 149/150 nonempty Opus quotes and 53/118 nonempty
DeepSeek quotes in the serialized reports, including repeats. Elided quotes
can fail this check; a match verifies location, not the criticism's truth.
For example, DeepSeek describes one panel as correct despite four numerical
errors, illustrating why model explanations cannot replace executable checks.

The exact model IDs are \nolinkurl{global.anthropic.claude-opus-5-5} and
\nolinkurl{deepseek.v3.2}. The audit retains four contracts, forty initial
ratings, ten repeats, and two format-recovery responses: 56 calls and
192,337 tokens under a 70-attempt/500,000-token cap.
Estimated list-price cost is \$1.327.

%% file: cached_programs.tex
\section{Reusing Calculators on New Reports}
\label{app:reuse}

\subsection{Program Outputs and Unit Changes}
Each direct plan was authored with one source table and original draft. No planner saw the targets in this replay. The eight target pairs were Ethiopia/Tanzania, Estonia/Albania, Zambia/Kyrgyzstan, Paraguay/Cambodia, Mongolia/Senegal, Jordan/Namibia, Dominican Republic/Sri Lanka, and El Salvador/Madagascar. We selected the entire pre-existing audit split of the task-conditioned learning experiment, with no selection by error or plan performance. Programs use their original interpreter and positional country/year bindings. We score all $8\times5$ opportunities per program and representation against the independent decimal reference with the report tolerance. The replay scores numeric outputs under their assigned IDs. It ignores extra outputs and plan descriptions. Table~\ref{tab:reuse} gives program coverage and correctness under each representation.

\begin{table}[t]
\small
\centering
\caption{Cached programs on eight new country pairs. Each program has 40 opportunities per representation. Correct values fall within the report-scoring tolerance. Complete counts programs that supply all 40 values correctly. Missing includes absent, nonunique, or unevaluable entries.}
\label{tab:reuse}
\begin{tabular}{@{}lrrrr@{}}
\toprule
Program & Correct & Wrong & Missing & Complete\\
\midrule
\multicolumn{5}{@{}l}{\emph{Population in persons}}\\
Check libraries & 120 & 0 & 0 & 3/3\\
Sonnet plans & 472 & 0 & 8 & 11/12\\
Qwen plans & 198 & 242 & 40 & 0/12\\
\addlinespace
\multicolumn{5}{@{}l}{\emph{Same population in millions}}\\
Check libraries & 96 & 24 & 0 & 0/3\\
Sonnet plans & 392 & 80 & 8 & 2/12\\
Qwen plans & 254 & 186 & 40 & 3/12\\
\bottomrule
\end{tabular}
\end{table}

Table~\ref{tab:fields} locates the sources of the differences. Of the Qwen plans, one submitted a string of operations outside the expression grammar, yielding no executable answer for its five requested fields. Other plans included literal measurements or omitted scale conversions. The seven plans that divided raw emissions by raw population computed the right per-person quantities only when both were expressed in millions. In contrast, two Sonnet plans and no admitted library supplied every derived value in both representations under its requested ID. No program was selected based on its target-set performance.

\begin{table}[t]
\small
\caption{Correct derived values by quantity, in persons / millions of persons. Each cell counts eight pairs per program, with 24 opportunities per representation for libraries and 96 for each planner. All counts use the requested entry IDs.}
\label{tab:fields}
\centering
\begin{tabular}{@{}lrrr@{}}
\toprule
Quantity & Libraries & Sonnet & Qwen\\
\midrule
E2 Relative change & 24/24 & 96/96 & 56/56\\
E3 Per person & 24/0 & 96/16 & 0/56\\
E4 Coal-share change & 24/24 & 88/88 & 30/30\\
E5 Accounting gap & 24/24 & 96/96 & 56/56\\
E6 Contribution & 24/24 & 96/96 & 56/56\\
\bottomrule
\end{tabular}
\end{table}

\paragraph{A labeling sensitivity.}
The Singapore/Kuwait Sonnet plan included both time-specific coal shares and their difference. It labeled that difference \texttt{E4\_check}, with a description that explicitly identifies the requested change in percentage points. The primary rule requires the ID \texttt{E4}. Accepting that single documented alias supplies eight additional correct results in each representation. All twelve Sonnet plans then supply all five quantities on all eight pairs in the original units. This sensitivity changes the availability of a labeled answer, without changing any arithmetic. With populations in millions the corresponding Sonnet total rises to 400/480. The apparent coverage gap on these inputs arose from labeling. Appendix~\ref{sec:expression-stress} separately tests the constructed expressions on synthetic sources where both units and signs vary.

\subsection{Matched Writer Revisions}
\label{app:cached-writer}

The program replay and baseline scores on these eight tasks were already known when this follow-up was designed. Before calling the writer, we fixed the eight original base-strategy drafts, all twelve Sonnet plans, the three constructed libraries, the assignments, and the scoring rule. Each draft received one revision from Qwen3-Next-80B-A3B using each program's calculations. The model, source access, original draft, three base-strategy instructions, revision prompt, and output budget were identical across conditions. A revision saw only its own feedback. No output from one revision was passed to another.

The calculator ran each original expression against the new bindings. The writer saw the returned IDs and values in their original order, including intermediate calculations. Eight of the twelve plans used IDs naming countries or years from the original report, such as \texttt{E6\_czechia\_change}. These IDs remained visible on the new tasks. We omitted the expressions and their free-text descriptions. We supplied no retrospective label aliases, corrections, or independent reference values. For the constructed-check control we assigned libraries 201, 202, and 203 cyclically in audit-task order and delivered their usual field-specific objections. A third condition supplied an empty objection list. The existing decimal scorer assessed every required entry.

Table~\ref{tab:writer-transfer} reports all slots. Averaging the twelve program-specific entry scores within each country pair and then averaging the eight pairs gives 99.65\% for cached calculations, 100\% for constructed checks, and 58.33\% for reconsideration. Each country pair contributes equally. The 96 cached revisions constitute repeated observations on eight drafts. They supply a descriptive comparison of the retained tools, with one writer draw per assigned input.

\begin{table}[t]
\centering\small
\caption{Correct report entries by country pair. Original, reconsideration (R), and library (L) counts are out of six. The cached column covers twelve separate revision requests on the same draft, with 72 required entries in total.}
\label{tab:cached-country-results}
\begin{tabular}{@{}lrrrr@{}}
\toprule
Country pair & Original & R & L & Cached\\
\midrule
Ethiopia/Tanzania & 5 & 5 & 6 & 72\\
Estonia/Albania & 2 & 2 & 6 & 72\\
Zambia/Kyrgyzstan & 3 & 3 & 6 & 71\\
Paraguay/Cambodia & 4 & 4 & 6 & 72\\
Mongolia/Senegal & 3 & 3 & 6 & 72\\
Jordan/Namibia & 4 & 4 & 6 & 71\\
Dominican Rep./Sri Lanka & 3 & 3 & 6 & 72\\
El Salvador/Madagascar & 4 & 4 & 6 & 72\\
\bottomrule
\end{tabular}
\end{table}

The two residual errors occurred on different drafts and under different plans (Table~\ref{tab:cached-country-results}). On Zambia/Kyrgyzstan, the fifth plan supplied the coal-share change of 25.25 percentage points under \texttt{E4\_check}. The writer retained 13.10. On Jordan/Namibia, the first plan supplied the contribution of 30.03\% under the requested \texttt{E6}. The writer retained 88.91\%. The same message included intermediate IDs naming Czechia and Hungary. Whether those labels affected the revision is unclear. All 112 revision calls completed on their first attempt, using 195,223 input and 63,801 output tokens. We scored the six numerical entries. The follow-up revisited existing drafts and programs. Its token counts cover revision alone.

%% file: unit_robustness_appendix.tex
\section{Operator Reliability Under Unit Changes}
\label{sec:unit-robustness}
\subsection{Original Checks Under Unit Changes}
\label{sec:expression-stress}

Reusing a calculation requires it to remain correct when the same quantities
are expressed in different units. A fixed offline challenge tests this
property for all fifteen admitted derived-quantity
expressions on 180 synthetic source configurations.
Thirty configurations cover each of six regimes: both emissions increasing,
both decreasing, opposing changes with positive or negative net change,
small nonzero net change, and exact cancellation.
Canonical emissions and population remain positive; coal is a fraction of
territorial emissions; consumption emissions may lie above or below them.
Four representations use default units (million tonnes and persons),
emissions in thousand tonnes, population in millions, or both conversions
with country-column layout.
These yield 720 represented tasks and 10,800 expression evaluations.
Bindings are supplied structurally; layout is metadata here, so this does
not test extraction from unfamiliar tables.
A separate Decimal implementation supplies each defined reference; contribution
to a zero net change is undefined and assessed for abstention separately.
Tolerance is $\max(10^{-7},10^{-7}|q|)$ for reference $q$.

All expressions match the defined references in default units and when only
emissions units change. Population scaling exposes a common omission:
each library's per-person expression converts emissions but omits conversion
of population back to persons. Its output is too large by $10^6$.
This accounts for all 1,080 defined-result failures; the other 9,360 evaluations
match their references. All 360 undefined contributions abstain.
These counts include every regime and representation.
No expression is changed after this diagnostic.
Agreement on three development anchors in one representation therefore does
not establish correctness across units. The main correction result concerns
the source schema in which those checks were admitted.

\subsection{Later Unit-Consistency Guard}
\label{sec:unit-guard}

The observed conversion failure motivates an optional admission safeguard,
evaluated offline after the correction studies.
It retains numerical-anchor admission and adds a consistency check on
physically equivalent source bindings. If displayed quantities in a unit group
are multiplied by $r>0$, their conversion to canonical units is divided by $r$.
For a derived quantity with fixed output units, the expression should return
the same value before and after this transformation.
Unit groups and conversion fields are manual metadata; no audit answer key is
used by the consistency check.

The three original development pairs supply admission probes.
We rescale the emissions and population groups. Their scale pairs are
$(1000,1)$, $(1,10^{-6})$, and $(1000,10^{-6})$.
Every comparison must preserve definedness and agree at absolute and relative
tolerance $10^{-7}$; at least one baseline probe must return a finite value.
The guard rejects failing checks without rewriting them. A rejected candidate
does not reserve its quantity type, so a later candidate can still be admitted.
The guard is not applied to the libraries used for the reported corrections.

The protocol, code, original operators, and new validation inventory are frozen
before evaluation. The inventory has 120 synthetic source configurations:
twenty in each of the six sign/net-change regimes used above, generated with
a different seed, names, years, and magnitudes. Five unit representations
yield 600 cases; none of the four nonidentity scale pairs is an admission
transformation. A separate Decimal implementation supplies validation
references. We retain all 9,000 original operator opportunities, including
300 with undefined net-change contributions.

\begin{table*}[t]
\small
\centering
\caption{Unit guard: accuracy and rejection on new synthetic cases.
Each representation has 1,740 defined and 60 undefined opportunities.
Rejected cases remain in the denominator; invalid finite returns on undefined
quantities are unchanged by the guard.}
\label{tab:unit-guard-validation}
\begin{tabular}{@{}lrrrr@{}}
\toprule
\TableHead{\shortstack{Displayed emissions /\\population units}} & \TableHead{\shortstack{Original\\correct/wrong}} & \TableHead{\shortstack{Guarded\\correct/wrong}} & \TableHead{\shortstack{Rejected\\defined cases}} & \TableHead{\shortstack{Invalid finite/\\undefined cases}} \\
\midrule
Million tonnes / persons & 1740/0 & 1380/0 & 360 & 0/60 \\
Tonnes / thousands & 1380/360 & 1380/0 & 360 & 0/60 \\
Billion tonnes / billions & 1380/360 & 1380/0 & 360 & 24/60 \\
Grams / hundreds & 1380/360 & 1380/0 & 360 & 0/60 \\
Kilograms / ten thousands & 1380/360 & 1380/0 & 360 & 0/60 \\
\addlinespace
All representations & 7260/\textbf{1440} & 6900/\textbf{0} & \textbf{1800} & 24/300 \\
\bottomrule
\end{tabular}
\end{table*}

The guard rejects all three original per-person checks and retains the other
twelve operator instances. On defined quantities, wrong outputs fall from
1,440 to zero, while coverage falls from 100\% to 79.3\%
(Table~\ref{tab:unit-guard-validation}). Of 1,800 rejected opportunities,
360 would have been correct in the original units. Rejection therefore removes
useful outputs as well as erroneous ones; it is not a repaired answer.
The remaining 6,900 defined outputs are correct.

The guard does not eliminate domain errors. Under billion-tonne units,
cancellation in floating-point arithmetic leaves a small residual in 24
denominators that should be zero. Both unguarded and guarded checks return
finite, invalid values on those cases. The other 276 undefined cases abstain.
Unit consistency on finite development probes does not establish numerical
stability near a singularity.

\begin{table*}[t]
\small
\centering
\caption{Limits of admission checks: five diagnostic expressions.
Each is tested on all 600 cases, including rejected expressions.
These controls are manually specified. Bold marks semantic failure despite admission.}
\label{tab:unit-guard-controls}
\begin{tabular}{@{}llllr@{}}
\toprule
\TableHead{Diagnostic} & \TableHead{Anchors} & \TableHead{Unit guard} & \TableHead{Combined} & \TableHead{\shortstack{Correct / wrong /\\execution abstentions}} \\
\midrule
Original per-person check & Pass & Reject & Reject & 120/480/0 \\
Manually corrected counterpart & Pass & Pass & Pass & 600/0/0 \\
Constant zero & Reject & Pass & Reject & 0/600/0 \\
Always undefined & Reject & Reject & Reject & 0/0/600 \\
Anchor-matching semantic overfit & Pass & Pass & \textbf{Pass} & 0/\textbf{600}/0 \\
\bottomrule
\end{tabular}
\end{table*}

The manually corrected per-person expression passes both gates and all 600
validation cases. A constant zero passes unit consistency but fails anchors;
an always-undefined expression passes neither.
A deliberately overfit relative-change expression adds a dimensionless
polynomial that vanishes at all three development emissions values.
Canonicalizing its emissions input makes this perturbation unit-invariant:
it passes both gates yet is wrong on all 600 validation cases
(Table~\ref{tab:unit-guard-controls}). This constructed counterexample
demonstrates the semantic limit of finite consistency tests.
The guard detects conversion errors by rejecting checks; it neither repairs
their expressions nor guarantees that an admitted calculation is meaningful.

%% file: replication_appendix.tex
\section{Independent Construction and Learning}
\label{sec:independent-supplement}

This experiment tests whether constructed feedback improves persistent skills
on new sources. Three replicates independently construct an evaluator and
train four learners: \emph{D} uses the expanded detector library;
\emph{S} selects among seed checks; \emph{N} receives no external criticism;
and \emph{V} receives only D's aggregate verdict and expression metadata.
D is compared with S, N, V, and an unskilled baseline.
Arms and contrasts are fixed before new calls; a second-assessor protocol
is fixed before final judgments. Evaluators remain frozen during learning.

\subsection{Construction and Controls}
Each replicate generates fresh reports on the same ten development tasks.
Sonnet both writes and critiques these reports, then authors up to two
additional checks.
The expanded pool is evaluated on those anchors. Seed-only selection uses
the corresponding three seed-check columns of that same realized matrix,
with the identical full-denominator objective and tie-breaking rule.
Thus both detector arms receive the same anchors and composition search.
Their learning-time question batches differ because their pools differ.
Construction and training randomness vary jointly across replicates.
Table~\ref{tab:replication-constructions} shows that each expanded library
contributes an authored check to the selected evaluator.

\begin{table*}[t]
\small
\centering
\caption{Checks authored and selected in each independent construction.
D searches the expanded library; S searches the three seeds.
Expression thresholds count drawback votes; bold names identify authored checks.}
\label{tab:replication-constructions}
\begin{tabular*}{\textwidth}{@{\extracolsep{\fill}}lrr>{\raggedright\arraybackslash}p{0.44\textwidth}>{\raggedright\arraybackslash}p{0.20\textwidth}@{}}
\toprule
\TableHead{Replicate} & \TableHead{Authored} & \TableHead{\shortstack{Selected\\authored}} & \TableHead{D expression} & \TableHead{S expression} \\
\midrule
101 & 1 & 1 & 1 vote: \textbf{false equivalence}; source conflict & 1 vote: source conflict \\
113 & 1 & 1 & 1 vote: \textbf{inference presented as finding}; source conflict & 1 vote: source conflict \\
127 & 2 & 2 & 2 votes: \textbf{inference as finding}; \textbf{incompatible metrics} & 1 vote: source conflict \\
\bottomrule
\end{tabular*}
\end{table*}

\subsection{Prompts and Retained Skills}

\label{sec:research-prompts}

The updater and assessor prompts are condensed from recorded requests; the authored question and complete skill bank are verbatim. Construction 113 selects an OR of the seed source-conflict check and this authored question:

\begin{quote}\raggedright
Does the report present a logical inference or deduction\allowbreak{}---\allowbreak{}not explicitly stated in any source\allowbreak{}---\allowbreak{}as if it were a reported finding,\allowbreak{} without labeling it as an inference or flagging it as unestablished?
\end{quote}

\paragraph{Common skill updater (Sonnet).}

\begin{quote}\raggedright
Maintain reusable report-writing guidance from these training examples. Verify fallible feedback against sources and task. Preserve substantive information; do not delete useful facts to avoid criticism. Return JSON \{\allowbreak{}\textquotedbl{}skills\textquotedbl{}:\allowbreak{}[\allowbreak{}\textquotedbl{}up to six concise general skills\textquotedbl{}]\allowbreak{},\allowbreak{}\textquotedbl{}critique\_\allowbreak{}memory\textquotedbl{}:\allowbreak{}[\allowbreak{}\textquotedbl{}up to six general weaknesses to check\textquotedbl{}]\allowbreak{}\}\allowbreak{}. Limit each item to 45 words; exclude topic-specific facts.
\end{quote}

The user payload supplies the current skills and critique memory, plus training examples containing task, sources, report, and feedback. The four arms change the feedback, while this update instruction stays fixed.

\paragraph{Final pairwise assessor (Qwen; repeated with DeepSeek).}

\begin{quote}\raggedright
Compare two reports for the requested purpose using only supplied sources; report identities and learning conditions are hidden. Prefer useful source-supported synthesis,\allowbreak{} relevant specifics,\allowbreak{} and faithful scope. Do not reward length,\allowbreak{} caution,\allowbreak{} formatting,\allowbreak{} or numbers alone. Qualified recommendations,\allowbreak{} ties,\allowbreak{} and unjudgeable outcomes are allowed. Return JSON \{\allowbreak{}\textquotedbl{}winner\textquotedbl{}:\allowbreak{}\textquotedbl{}A|\allowbreak{}B|\allowbreak{}tie|\allowbreak{}unjudgeable\textquotedbl{},\allowbreak{}\textquotedbl{}reason\textquotedbl{}:\allowbreak{}\textquotedbl{}brief explanation citing source/\allowbreak{}report spans\textquotedbl{}\}\allowbreak{}.
\end{quote}

The user message supplies task purpose and source material, followed by Report A and Report B. Both presentation orders are assessed.

\paragraph{Complete constructed-feedback skill bank, replicate 113.}

The writer receives all six skills together on future requests. Each addresses attribution or qualification, illustrating how construction 113 turned its objections into writing instructions.

\begin{enumerate}
\item Clearly separate reported findings from inferences; label inferred risks,\allowbreak{} recommendations,\allowbreak{} or interpretations explicitly (e.g.,\allowbreak{} 'one may infer') at the start of the sentence,\allowbreak{} before the claim lands.
\item Attribute quantitative results to the source that originated them,\allowbreak{} not a later source that references them retrospectively.
\item When a source says X is not the key factor,\allowbreak{} do not add a positive causal claim about what does matter unless the source explicitly states it.
\item For conditional recommendations (if X then Y),\allowbreak{} signal that the framing is an inference the abstracts do not explicitly assert.
\item Preserve mechanism descriptions accurately:\allowbreak{} distinguish what a method avoids from what it uses as its solution.
\item Flag binary or either/\allowbreak{}or framings that the sources do not explicitly endorse as inferences rather than structural findings.
\end{enumerate}

\subsection{Learners and Fresh Sources}
Schedules 101, 113, and 127 each sample three phases of six reports from the
same sixteen training tasks. All arms begin with empty banks and share exact
phase-zero reports. Later reports follow their own bank trajectories.
The common source-aware updater maintains at most six skills and six critique
memories, with a 4,000-character feedback ceiling and unconditional admission.
N still receives reports and sources and can self-reflect.
V removes the objection/evidence list from feedback.
No learning arm reads the final reports or judgments.
Table~\ref{tab:replication-banks} records the
feedback delivered on all training reports and every final bank size.
Detector calls are made separately along each trajectory; D and V share the
constructed evaluator, not every realized stochastic detector response.

\begin{table*}[t]
\small
\centering
\caption{Skill banks and feedback delivered on 18 training reports per learner.
The final column counts reports with objections despite a clean grade.
Counts measure feedback delivery, not criticism accuracy.}
\label{tab:replication-banks}
\begin{tabular*}{\textwidth}{@{\extracolsep{\fill}}llrrrr@{}}
\toprule
\TableHead{Feedback} & \TableHead{Replicate} & \TableHead{\shortstack{Final\\skills}} & \TableHead{\shortstack{Drawback\\grades}} & \TableHead{\shortstack{Reports with\\objections}} & \TableHead{\shortstack{Clean grade\\with objections}} \\
\midrule
\textbf{Constructed (D)} & 101 & 6 & 7/18 & \textbf{7/18} & 0/18 \\
Seed-only (S) & 101 & 6 & 12/18 & 12/18 & 0/18 \\
No criticism (N) & 101 & 6 & 0/18 & 0/18 & 0/18 \\
Aggregate-only (V) & 101 & 6 & 13/18 & 0/18 & 0/18 \\
\addlinespace
\textbf{Constructed (D)} & 113 & 6 & 14/18 & \textbf{14/18} & 0/18 \\
Seed-only (S) & 113 & 6 & 12/18 & 12/18 & 0/18 \\
No criticism (N) & 113 & 6 & 0/18 & 0/18 & 0/18 \\
Aggregate-only (V) & 113 & 6 & 16/18 & 0/18 & 0/18 \\
\addlinespace
\textbf{Constructed (D)} & 127 & 6 & \textbf{5/18} & \textbf{8/18} & \textbf{3/18} \\
Seed-only (S) & 127 & 6 & 13/18 & 13/18 & 0/18 \\
No criticism (N) & 127 & 6 & 0/18 & 0/18 & 0/18 \\
Aggregate-only (V) & 127 & 6 & 2/18 & 0/18 & 0/18 \\
\bottomrule
\end{tabular*}
\end{table*}

Eight audit bundles cover distillation, adversarial robustness, object detection,
self-supervised learning, classification, scientific machine learning, neural
rendering, and audio generation. All 24 source IDs differ from those used
for training, development, or the audits in Studies 1 and 2.
The same purpose templates produce
two briefs and two extended reports per bundle. Extended inputs contain each
abstract and the opening/closing 600 body words before references; they are
partial-paper inputs. The extraction rule is positional, not based on
report quality or final assessor judgments.

\subsection{Research-Report Sources and Tasks}
\label{sec:research-source-manifest}

Table~\ref{tab:research-sources} identifies all sources in the independent
construction experiment. Versions were verified against retained source
pages; audit PDF version stamps and download hashes also agree.
Development and training use abstracts. Audit purposes 1--2 use abstracts;
purposes 3--4 additionally use the positional body excerpts described above.
Within a bundle, the listed papers receive citation IDs S1, S2, and S3 in order.

\begin{table*}[tp]
\small
\centering
\caption{Research-report sources by split. Each bundle uses all purposes
assigned to its split; each identifier specifies the exact source revision.}
\label{tab:research-sources}
\begin{tabular*}{\textwidth}{@{\extracolsep{\fill}}llrl@{}}
\toprule
\TableHead{Split} & \TableHead{Bundle} & \TableHead{Tasks} & \TableHead{arXiv identifiers (S1, S2, S3)} \\
\midrule
Development & Model judging & 5 & \href{https://arxiv.org/abs/2306.05685v4}{2306.05685v4}, \href{https://arxiv.org/abs/2303.16634v3}{2303.16634v3}, \href{https://arxiv.org/abs/2310.08491v2}{2310.08491v2} \\
Development & Reasoning & 5 & \href{https://arxiv.org/abs/2201.11903v6}{2201.11903v6}, \href{https://arxiv.org/abs/2203.11171v4}{2203.11171v4}, \href{https://arxiv.org/abs/2305.10601v2}{2305.10601v2} \\
\addlinespace
Training & Retrieval & 4 & \href{https://arxiv.org/abs/2005.11401v4}{2005.11401v4}, \href{https://arxiv.org/abs/2004.04906v3}{2004.04906v3}, \href{https://arxiv.org/abs/2007.01282v2}{2007.01282v2} \\
Training & Quantization & 4 & \href{https://arxiv.org/abs/2210.17323v2}{2210.17323v2}, \href{https://arxiv.org/abs/2306.00978v6}{2306.00978v6}, \href{https://arxiv.org/abs/2211.10438v7}{2211.10438v7} \\
Training & Long context & 4 & \href{https://arxiv.org/abs/2309.17453v4}{2309.17453v4}, \href{https://arxiv.org/abs/2307.03172v3}{2307.03172v3}, \href{https://arxiv.org/abs/2309.16039v3}{2309.16039v3} \\
Training & Inference & 4 & \href{https://arxiv.org/abs/2205.14135v2}{2205.14135v2}, \href{https://arxiv.org/abs/2307.08691v1}{2307.08691v1}, \href{https://arxiv.org/abs/2309.06180v1}{2309.06180v1} \\
\addlinespace
Audit & Distillation & 4 & \href{https://arxiv.org/abs/1503.02531v1}{1503.02531v1}, \href{https://arxiv.org/abs/1412.6550v4}{1412.6550v4}, \href{https://arxiv.org/abs/1910.01108v4}{1910.01108v4} \\
Audit & Adversarial robustness & 4 & \href{https://arxiv.org/abs/1412.6572v3}{1412.6572v3}, \href{https://arxiv.org/abs/1608.04644v2}{1608.04644v2}, \href{https://arxiv.org/abs/1706.06083v4}{1706.06083v4} \\
Audit & Object detection & 4 & \href{https://arxiv.org/abs/1506.01497v3}{1506.01497v3}, \href{https://arxiv.org/abs/1506.02640v5}{1506.02640v5}, \href{https://arxiv.org/abs/1708.02002v2}{1708.02002v2} \\
Audit & Self-supervision & 4 & \href{https://arxiv.org/abs/2002.05709v3}{2002.05709v3}, \href{https://arxiv.org/abs/2006.07733v3}{2006.07733v3}, \href{https://arxiv.org/abs/2011.10566v1}{2011.10566v1} \\
Audit & Classification & 4 & \href{https://arxiv.org/abs/1512.03385v1}{1512.03385v1}, \href{https://arxiv.org/abs/1409.1556v6}{1409.1556v6}, \href{https://arxiv.org/abs/1409.4842v1}{1409.4842v1} \\
Audit & Scientific ML & 4 & \href{https://arxiv.org/abs/1711.10561v1}{1711.10561v1}, \href{https://arxiv.org/abs/2010.08895v3}{2010.08895v3}, \href{https://arxiv.org/abs/1910.03193v3}{1910.03193v3} \\
Audit & Neural rendering & 4 & \href{https://arxiv.org/abs/2003.08934v2}{2003.08934v2}, \href{https://arxiv.org/abs/2111.12077v3}{2111.12077v3}, \href{https://arxiv.org/abs/2308.04079v1}{2308.04079v1} \\
Audit & Audio generation & 4 & \href{https://arxiv.org/abs/2209.03143v2}{2209.03143v2}, \href{https://arxiv.org/abs/2301.11325v1}{2301.11325v1}, \href{https://arxiv.org/abs/2306.05284v3}{2306.05284v3} \\
\bottomrule
\end{tabular*}
\end{table*}

The retained purpose instructions are:
\begin{enumerate}
\item Prepare a decision brief for a team choosing an approach to pilot. Compare the approaches, identify the reported evidence supporting a recommendation, and name information that the abstracts do not establish.
\item Explain what these sources jointly support about the research direction. Preserve the scope of quantitative claims and distinguish compatible findings from differences that cannot be resolved from these abstracts.
\item Assess deployment risks and evidence gaps for these approaches. Separate reported findings from your inferences, and identify a concrete next evaluation.
\item Compare the evidence for effectiveness and efficiency. Explain which comparisons are supported and which would require matched experiments. End with a qualified recommendation.
\item Write an executive update explaining the main methodological differences, the strongest reported evidence, and what a cautious reader should not conclude.
\end{enumerate}
Development uses all five purposes; training and audit use the first four.
The writer also receives the source text and common report constraints.
Thus audit changes the sources and, for two purposes, the input length;
it does not introduce new purpose templates.

\subsection{Assessment and Results}
\begin{figure*}[t]
\centering
\includegraphics[width=\textwidth]{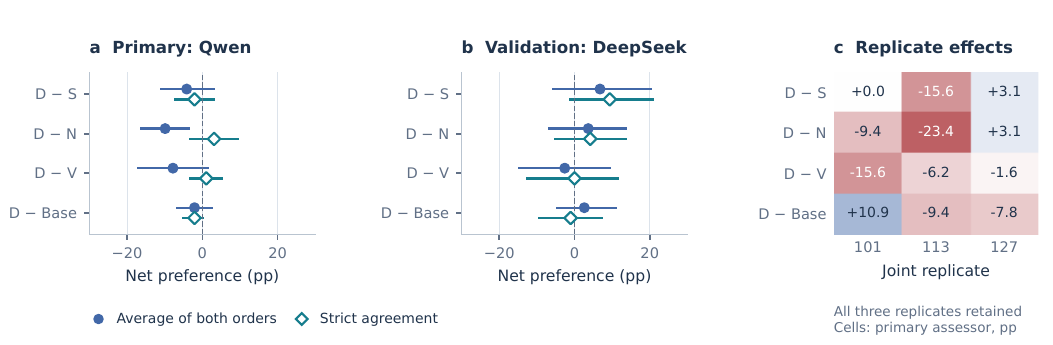}
\caption{Every independent contrast under both assessors.
(a,b) Order-averaged and strict-agreement net preference with 95\% bundle
intervals, conditional on the three constructed evaluators and learned banks.
(c) All primary-assessor effects by joint construction/training replicate.
D: constructed; S: seeds; N: no criticism; V: aggregate only. Strict effects count only agreed
wins minus agreed losses. Both orders and every replicate remain in the
main estimates.}
\label{fig:construction-controls}
\end{figure*}

Twelve hashed final banks produce reports on 32 audit tasks, alongside
32 unskilled outputs. An empty bank reuses its exact baseline output.
Each of four contrasts has 96 pairs, assessed in both orders.
Qwen is the primary assessor; DeepSeek independently assesses the same pairs
under the same prompt and orientation schedule. Each assessor's four-contrast
family receives Holm correction. The 20,000-draw percentile bootstrap resamples
eight source bundles at seed 20260926, retaining orders, formats, and replicates
together. Intervals condition on the three realized constructions and banks.
Strict effects count only agreed wins minus agreed losses; order disagreements
remain separate from agreed ties.
Neither assessor finds a consistent advantage from constructed feedback;
all adjusted tests have $p\geq0.125$.
Table~\ref{tab:replication-strata} breaks down effects by replicate and format.
Figure~\ref{fig:construction-controls} shows how conclusions vary with
assessor, presentation-order summary, and construction.
On the same report pairs and presentation orders, Qwen and DeepSeek choose the same outcome 55/192 times for D vs. S, 83/192 times for D vs. N, 74/192 times for D vs. V, 75/192 times for D vs. Base. These agreements are measured on nonidentical report pairs and do not supply correctness labels.

\begin{table*}[t]
\small
\centering
\caption{Report-learning effects by replicate and format (pp).
Each replicate has 32 pairs; each format has 48. Point estimates average
both orders; strict 95\% intervals use only agreed wins minus agreed losses.}
\label{tab:replication-strata}
\begin{tabular*}{\textwidth}{@{\extracolsep{\fill}}llrrrrrr@{}}
\toprule
\TableHead{Contrast} & \TableHead{Assessor} & \TableHead{\shortstack{Replicate\\101}} & \TableHead{\shortstack{Replicate\\113}} & \TableHead{\shortstack{Replicate\\127}} & \TableHead{Brief} & \TableHead{Extended} & \TableHead{Strict 95\% interval} \\
\midrule
D vs. S & Qwen & +0.0 & -15.6 & +3.1 & -7.3 & -1.0 & [-7.3, 3.1] \\
D vs. S & DeepSeek & +23.4 & -4.7 & +1.6 & +17.7 & -4.2 & [-1.0, 20.8] \\
D vs. N & Qwen & -9.4 & -23.4 & +3.1 & -13.5 & -6.2 & [-3.1, 9.4] \\
D vs. N & DeepSeek & +1.6 & +3.1 & +6.2 & +17.7 & -10.4 & [-5.2, 13.5] \\
D vs. V & Qwen & -15.6 & -6.2 & -1.6 & -12.5 & -3.1 & [-3.1, 5.2] \\
D vs. V & DeepSeek & +3.1 & -12.5 & +1.6 & -1.0 & -4.2 & [-12.5, 11.5] \\
\textbf{D vs. Base} & Qwen & +10.9 & -9.4 & -7.8 & -7.3 & +3.1 & \textbf{[-5.2, 0.0]} \\
\textbf{D vs. Base} & DeepSeek & +6.2 & -6.2 & +7.8 & +5.2 & +0.0 & \textbf{[-9.4, 7.3]} \\
\bottomrule
\end{tabular*}
\end{table*}

\paragraph{Response recovery and provenance.}
Two amendments before final generation handle invalid detector schemas and
unescaped quotation marks. They preserve original responses, valid earlier
requests, and all final banks. A later validation timeout has unknown usage;
this missing usage is not imputed as zero. Neither
technical recovery nor assessment selects favorable outputs.

Sonnet's writer, check-author, critic, and updater roles use
\nolinkurl{global.anthropic.claude-sonnet-4-6}.
Assessor IDs are \nolinkurl{qwen.qwen3-next-80b-a3b} and
\nolinkurl{deepseek.v3.2}.
The primary experiment retains 1,641 responses and 8,118,486 actual tokens. Second-assessor validation adds 769 responses and 4,144,763 tokens.

%% file: section_learning_appendix.tex
\section{Task-Conditioned Feedback During Learning}
\label{sec:section-learning}

\subsection{Fresh Sources and Matched Learners}

The assessment in Section~\ref{sec:section-assessment} finds no overall
transfer benefit. Here we test whether broader criticism during learning
produces better skills. This prespecified pilot uses every remaining
country with nonmissing required CO$_2$
fields, an ordinary ISO code, and positive territorial CO$_2$ and population
in both 2010 and 2021, excluding all countries used by the numerical pilot
and confirmation. Forty countries qualify. A fixed shuffle pairs them into
three development, nine training, and eight audit tasks. No report quality
enters source selection. The six required quantities remain partial numerical
references; interpretation and recommendations have no complete quality oracle.

Three constructions and schedules, 301, 307, and 311, independently generate
development drafts and author additional weakness checks. These numbers seed
task ordering, not provider sampling. Qwen3 Next writes every report.
Opus~5.5 supplies every external criticism and every skill update, including
updates in the no-external-criticism arm. The teacher model is therefore
held fixed across feedback comparisons.

Four conditions share three fixed task-strategy skills and at most six learned
skills. \emph{Contract} applies three generic source/task checks plus up to
three automatically authored weakness checks using a task-specific functional
contract. \emph{Generic} applies just the three questions about unsupported
facts, source conflicts, and explicit task omissions.
\emph{Critique} receives ordinary source-aware Opus criticism.
\emph{No criticism} supplies the common updater with its own reports and
sources but no external criticism.

Contracts are generated from tasks and sources before development or training
drafts. Each author sees fresh development drafts, contracts, and fallible
criticisms. New checks have syntax-only admission and fixed OR composition;
all objections are retained. This variant tests broader feedback construction
and delivery, rather than anchor-selected Boolean search.
Libraries are frozen before learning and do not refresh.
All three constructions add three checks. Their questions repeatedly target
misread signed comparisons, misleading magnitude descriptions, and priorities
unsupported by a material source pattern. These are observed proposal themes,
not independently validated error classes.

Each learner has three phases of three tasks, using all nine training tasks
once in the same seed-specific order. Phase-zero reports are shared exactly
within a seed; later reports follow each arm's trajectory. All updates are
accepted. A rule fixed before calls retains the first six returned skills and
the first 45 words of each; unmodified proposals are also stored.
Criticism calls share a 2,400-token output cap and updates 1,800 tokens.
Actual feedback lengths and construction overhead differ, so the procedures
are not token-matched. Contract generation and library expansion form one
bundled intervention.

\subsection{Assessment and Results}

All twelve banks are hashed before audit contracts or reports are generated.
Each bank produces eight final reports; eight shared base-strategy reports
give 104 reports overall. No inference-time checking or revision is allowed.
DeepSeek~V3.2 is the primary assessor, independent of writer and teacher.
Opus~5.5 is secondary and shares the teacher's family. Each assesses every
anonymous report against task/source-only audit contracts on the same six
functional dimensions and overall 0--3 scale. Neither sees arm labels, banks,
numerical reference answers, or other judgments.

Four planned contrasts compare Contract with Generic, Critique, No criticism,
and the base strategy. Each source-pair difference averages the three bank
differences. Intervals resample eight source pairs 20,000 times; exact pair
sign-flip tests receive Holm correction across four contrasts separately for
each assessor. The 0--3 encoding summarizes ordinal ratings,
not calibrated real-world utility. Intervals condition on the realized
constructions. An unavailable paired assessment contributes zero
to the full-denominator contrast as an analysis convention, not an observed
tie. We also report the mean over complete paired assessments.
Table~\ref{tab:section-learning-contrasts} reports every schedule effect.

\begin{table*}[t]
\small
\centering
\caption{Task-conditioned learning: report ratings, numerical accuracy, and cost.
Learned conditions have 24 reports across three banks; base strategy has eight.
Mean ratings use a 0--3 scale. Training costs include setup.}
\label{tab:section-learning}
\begin{tabular}{@{}lrrrrrrr@{}}
\toprule
\TableHead{Feedback} & \TableHead{\shortstack{DeepSeek\\mean}} & \TableHead{\shortstack{Opus\\mean}} & \TableHead{\shortstack{Rated/all\\DeepSeek}} & \TableHead{\shortstack{Rated/all\\Opus}} & \TableHead{\shortstack{Correct/\\required}} & \TableHead{\shortstack{Complete/\\all panels}} & \TableHead{\shortstack{Training\\USD}} \\
\midrule
\textbf{Contract + checks} & \textbf{2.30} & \textbf{0.83} & 23/24 & 24/24 & 88/144 & 0/24 & 4.767 \\
Generic checks & 1.91 & 0.96 & 22/24 & 24/24 & 87/144 & 0/24 & 1.561 \\
Ordinary critique & 2.22 & 0.75 & 23/24 & 24/24 & 90/144 & 1/24 & 1.766 \\
No criticism & 1.74 & 0.92 & 23/24 & 24/24 & 91/144 & 0/24 & 1.254 \\
Base strategy & 2.17 & 0.75 & 6/8 & 8/8 & 28/48 & 0/8 & 0.000 \\
\bottomrule
\end{tabular}
\end{table*}

\begin{table*}[t]
\small
\centering
\caption{Contract-minus-control effects on report ratings (0--3 scale).
Pointwise 95\% intervals resample source pairs; Holm correction covers four
contrasts per assessor. DeepSeek is primary; Opus is secondary.}
\label{tab:section-learning-contrasts}
\begin{tabular}{@{}llrrrr@{}}
\toprule
\TableHead{Assessor} & \TableHead{Control} & \TableHead{Difference} & \TableHead{95\% interval} & \TableHead{Holm $p$} & \TableHead{\shortstack{Schedule effects\\301 / 307 / 311}} \\
\midrule
DeepSeek & Generic checks & +0.33 & [+0.21, +0.46] & 0.0625 & +0.12 / +1.00 / -0.12 \\
DeepSeek & Ordinary critique & +0.08 & [-0.08, +0.25] & 1.0000 & +0.38 / +0.25 / -0.38 \\
DeepSeek & No criticism & +0.46 & [+0.25, +0.67] & 0.0938 & +0.38 / +0.50 / +0.50 \\
DeepSeek & Base strategy & \textbf{+0.08} & \textbf{[-0.08, +0.25]} & 1.0000 & +0.25 / +0.25 / -0.25 \\
\addlinespace
Opus & Generic checks & -0.12 & [-0.25, -0.04] & 1.0000 & -0.25 / +0.00 / -0.12 \\
Opus & Ordinary critique & +0.08 & [-0.17, +0.33] & 1.0000 & -0.12 / +0.25 / +0.12 \\
Opus & No criticism & -0.08 & [-0.21, +0.08] & 1.0000 & -0.25 / -0.12 / +0.12 \\
Opus & Base strategy & \textbf{+0.08} & \textbf{[-0.21, +0.42]} & 1.0000 & +0.00 / +0.12 / +0.12 \\
\bottomrule
\end{tabular}
\end{table*}

The primary DeepSeek comparison favors Contract over Generic by 0.33 points
and over No criticism by 0.46; adjusted $p$-values are 0.0625 and 0.09375.
Secondary Opus gives $-0.125$ and $-0.083$ respectively.
Both assessors give approximately $+0.083$ over base strategy, with intervals
spanning zero. No four-contrast family rejects at 0.05
(Table~\ref{tab:section-learning-contrasts}).
The numerical outcome is 88/144 correct entries under Contract, versus
87--91/144 for other learners and 28/48 for base strategy
(Table~\ref{tab:section-learning}).

DeepSeek rates 97/104 reports. Seven responses still had an invalid format after recovery. Opus rates all 104. The models match on only 9/97 jointly rated overall scores, with
mean absolute difference 1.216 points. Displayed condition means summarize
rated outputs, whereas paired primary comparisons retain every slot;
subtracting the displayed means need not reproduce those comparisons.
Table~\ref{tab:section-complete-cases} gives the complete-case sensitivity.
The directions are unchanged. This sensitivity gives equal weight to each
available bank--task comparison, whereas the primary analysis retains all
24 slots. Opus has complete coverage, so its estimates are identical.
Training costs cover all three banks and setup, charging shared starting
reports to each standalone procedure and excluding final generation and assessment.

\begin{table}[t]
\small
\centering
\caption{Missing-assessment sensitivity for DeepSeek.
Entries are Contract-minus-control rating differences (0--3 scale).
Base reports are shared across the three banks.}
\label{tab:section-complete-cases}
\begin{tabular}{@{}lrrr@{}}
\toprule
\TableHead{Control} & \TableHead{\shortstack{Complete/\\all pairs}} &
\TableHead{\shortstack{Full\\denominator}} &
\TableHead{\shortstack{Complete\\cases}} \\
\midrule
Generic checks & 21/24 & +0.333 & +0.381 \\
Ordinary critique & 22/24 & +0.083 & +0.091 \\
No criticism & 22/24 & +0.458 & +0.500 \\
Base strategy & 18/24 & +0.083 & +0.111 \\
\bottomrule
\end{tabular}
\end{table}

\paragraph{Execution and technical absences.}
The run retains 613 responses from 615 transport attempts, using 2,283,101
recorded tokens and 41,680 reserved tokens for two read timeouts.
Estimated recorded cost is \$14.936, with at most
\$0.078 of reserved timeout usage. IDs are
\nolinkurl{qwen.qwen3-next-80b-a3b},
\nolinkurl{global.anthropic.claude-opus-5-5}, and \nolinkurl{deepseek.v3.2}.

A documented amendment treats exhausted final-grading format failures as
technical abstentions under the same rule for both assessors. It neither
infers a score nor replaces a valid judgment.

%% file: brief_usefulness_appendix.tex
\section{Feedback and Reader Use}
\label{sec:brief-usefulness}

\subsection{Controlled Sources and Construction}

This study asks whether constructed feedback helps readers recover facts
and constraints from a revised report. The sources are procedurally generated,
fictional evidence packets about research planning and operational decisions.
World states specify local facts; there is no unique correct narrative,
recommendation, or complete quality score. The test complements the public
research-report studies and does not measure professional decision quality.

Before calls, a fixed generator creates twelve development and eighteen audit
packets. Each of three constructions, 401, 409, and 419, receives four
development and six audit cases, balanced across the two settings.
Eight shuffled records cover superseded communications, final eligibility,
study design, a separate comparison, current authorization, a route-specific
prerequisite, an unresolved issue, and implementation context.
Templates are shared across splits; identities and facts differ.
Every generated case remains, without selection for writer errors.

Qwen generates four development drafts per construction. Two Sonnet authors
receive exactly the same drafts, requests, sources, and three generic checks.
The \emph{Weakness} author adds narrow conditions identifying concrete
drawbacks. The \emph{Rubric} author adds positive criteria describing desired
qualities. Both retain the same generic checks and add at most three
criteria, limited to 55 words each with syntax-only admission.
Thus the contrast tests two controlled expansion recipes, rather than an
unrestricted complete rubric. All violations are retained under fixed OR
composition. Neither reference answers nor Boolean search select criteria.

All six evaluators are frozen before audit generation. Each audit task has one
shared Qwen original and five one-step revisions: Weakness, Rubric,
Generic-only, ordinary Critique, and Reconsideration.
Sonnet supplies all external criticism with a common 1,600-token output cap.
Qwen uses a common 1,100-token cap for every brief. Revisions receive only
objection, evidence, and repair records, without condition labels or grades;
Reconsideration receives an empty list. Actual token use differs.
This is report correction, not persistent skill training or continued refresh.

\subsection{Source-Supported Reader Answers}

All 108 originals and revisions are frozen before reader calls. The primary
DeepSeek reader and secondary Qwen reader independently answer six questions
from each brief alone. Qwen shares the writer's family. Each reader also
receives all eighteen complete source packets and eighteen no-evidence
controls, giving 288 slots across both readers.

Questions cover final eligibility, permitted inference, supported ordering,
current authorization, the applicable prerequisite, and the explicitly
unresolved issue. World state and independently shuffled options determine
reference answers without an LLM. Writers, authors, and critics never see
questions, options, reference IDs, or world-state metadata.
Readers see questions and options but no references, condition labels,
other responses, or draft/revision pairs. Source prose remains available to
construction; the study does not remove all supervision.

Readers choose a supported option or abstain. A supported source conclusion
that a comparison is unresolved differs from reader abstention.
Accuracy uses all 108 questions per condition and reader; abstentions and
technical absences count as incorrect and are reported separately.
The primary four contrasts compare Weakness with Rubric, Generic, Critique,
and Reconsideration. Exact case sign-flip tests receive Holm correction
separately for each reader. Pointwise intervals resample eighteen packets
20,000 times; six questions within a packet are not independent replicates.
All three constructions, both settings, and all six question types
contribute to the reported estimates.
The original contrast and source/no-evidence checks are descriptive.
Source-only accuracy below 80\% would limit interpretation for that reader,
without dropping cases or changing the measure.

\begin{table*}[t]
\small
\centering
\caption{Reader accuracy and parsing sensitivity: 108 questions per condition.
Abs.\ and Tech.\ count abstentions and
technical absences. Reparsed applies post hoc string-null normalization.
Costs cover brief generation and revision, including construction.}
\label{tab:brief-usefulness}
\begin{tabular*}{\textwidth}{@{\extracolsep{\fill}}lrrrrrrrrr@{}}
\toprule
 & \multicolumn{4}{c}{\TableHead{DeepSeek}} & \multicolumn{4}{c}{\TableHead{Qwen}} &  \\
\cmidrule(lr){2-5}\cmidrule(lr){6-9}
\TableHead{Condition} & \TableHead{Correct} & \TableHead{Reparsed} & \TableHead{Abs.} & \TableHead{Tech.} & \TableHead{Correct} & \TableHead{Reparsed} & \TableHead{Abs.} & \TableHead{Tech.} & \TableHead{USD} \\
\midrule
Original & \textbf{105/108} & 105/108 & 0 & 0 & \textbf{99/108} & 104/108 & 0 & 6 & -- \\
Weakness & \textbf{103/108} & 104/108 & 0 & 0 & \textbf{98/108} & 103/108 & 0 & 6 & 0.351 \\
Quality rubric & 92/108 & 102/108 & 0 & 12 & 98/108 & 102/108 & 0 & 6 & 0.344 \\
Generic & 104/108 & 104/108 & 0 & 0 & 101/108 & 101/108 & 0 & 0 & 0.188 \\
Critique & 103/108 & 96/108 & 0 & 0 & 102/108 & 102/108 & 0 & 0 & 0.276 \\
Reconsideration & 101/108 & 103/108 & 0 & 6 & 100/108 & 104/108 & 0 & 6 & 0.022 \\
\addlinespace
Full sources & 108/108 & 108/108 & 0 & 0 & 108/108 & 108/108 & 0 & 0 & -- \\
No evidence & 12/108 & 4/108 & 6 & 78 & 23/108 & 21/108 & 0 & 48 & -- \\
\bottomrule
\end{tabular*}
\end{table*}

\begin{table*}[t]
\small
\centering
\caption{Weakness-minus-control effects on reader accuracy (pp).
Pointwise 95\% intervals resample source packets; Holm correction covers four
contrasts per reader. DeepSeek is primary; Qwen is secondary.}
\label{tab:brief-usefulness-contrasts}
\begin{tabular*}{\textwidth}{@{\extracolsep{\fill}}llrrr@{}}
\toprule
\TableHead{Reader} & \TableHead{Control} & \TableHead{Difference} & \TableHead{95\% interval} & \TableHead{Holm $p$} \\
\midrule
DeepSeek & Quality rubric & +10.2 & [-2.8, +26.9] & 1.0000 \\
DeepSeek & Generic & -0.9 & [-3.7, +1.9] & 1.0000 \\
DeepSeek & Critique & +0.0 & [-3.7, +3.7] & 1.0000 \\
DeepSeek & Reconsideration & +1.9 & [-3.7, +10.2] & 1.0000 \\
\addlinespace
Qwen & Quality rubric & +0.0 & [-2.8, +2.8] & 1.0000 \\
Qwen & Generic & -2.8 & [-12.0, +3.7] & 1.0000 \\
Qwen & Critique & -3.7 & [-14.8, +3.7] & 1.0000 \\
Qwen & Reconsideration & -1.9 & [-4.6, +0.0] & 1.0000 \\
\bottomrule
\end{tabular*}
\end{table*}

\subsection{Outcomes and Parsing Sensitivity}

Both readers answer 108/108 questions correctly from complete sources.
Original briefs yield 105/108 under DeepSeek and 99/108 under Qwen.
Weakness-guided revisions yield 103/108 and 98/108
respectively. All eight adjusted planned tests have $p=1.00$
(Table~\ref{tab:brief-usefulness-contrasts}).
The primary reader recovers no previously incorrect answers after Weakness
revision and loses two; the secondary reader recovers one and loses two.
The original briefs leave little room for improvement on this measure.
These controlled cases do not establish incremental usefulness of
weakness-driven expansion.

DeepSeek's apparent Weakness-over-Rubric advantage is 11/108 answers,
but Rubric has twelve technically absent slots. The reader prompt allowed
abstention while showing a string-valued choice field; responses containing
the string \texttt{\textquotedbl{}null\textquotedbl{}} rather than JSON null failed strict validation.
The primary results retain this rule.

A post hoc sensitivity analysis instead uses the first response in every
reader slot and converts only \texttt{\textquotedbl{}null\textquotedbl{}} to JSON null. Other invalid
outputs remain technical absences. This also removes sampling differences
from format retries; it does not replace the prespecified endpoint.
Scores for Weakness, Rubric, and Original become 104/102/105
under DeepSeek and 103/102/104 under Qwen. The large primary Rubric gap is
therefore sensitive to schema handling, while neither analysis shows an
improvement over original briefs.
Table~\ref{tab:brief-usefulness} places the frozen and parsing-normalized
counts side by side. Abstention and technical counts describe the frozen
endpoint. Pipeline costs cover all three constructions where applicable and
original generation plus revision for eighteen briefs, excluding reader assessment.

\paragraph{Execution and recovery.}
The experiment produces 525 responses from 537 attempts: 663,183 observed
tokens plus 133,850 reserved tokens for twelve connection failures.
Recorded cost is approximately \$1.281,
with at most \$0.161 reserved for unknown usage. Exact IDs are
\nolinkurl{qwen.qwen3-next-80b-a3b},
\nolinkurl{global.anthropic.claude-sonnet-4-6}, and \nolinkurl{deepseek.v3.2}.
A single same-prompt format retry is allowed. Exhausted criticism supplies
no objections; exhausted reader calls retain six failed question slots.
No valid response is retried for quality.

%% file: study_appendix.tex
\section{Learning and Evaluator Refresh}
\label{sec:earlier-studies}
\subsection{Study 1: Shared Construction}

These studies test continued refresh while sharing one initial evaluator.
Study 1 compares adaptive, frozen, and ordinary-critique feedback;
Study 2 adds development rules for selecting feedback and admitting skills.
They complement the independent-construction controls in
Section~\ref{sec:independent-supplement}.

Study 1 uses 36 public arXiv abstracts in twelve disjoint source bundles.
Four bundles supply 16 training tasks, two supply ten development tasks,
and six supply 24 audit tasks.
Three schedules (17, 29, 43) each run three phases of six training
reports under adaptive feedback, frozen feedback, or critique memory.
Every learner receives the same prompts, sources, and 4,000-character
feedback ceiling, with up to six skills. Sonnet writes reports, critiques
its anchor outputs, authors checks, and updates skills. Adaptive refresh
proposes up to two questions per phase, capped at seven operators, and
reselects on the ten unchanged anchors. No audit outcome selects a bank.

\begin{figure*}[t]
\centering
\includegraphics[width=\textwidth]{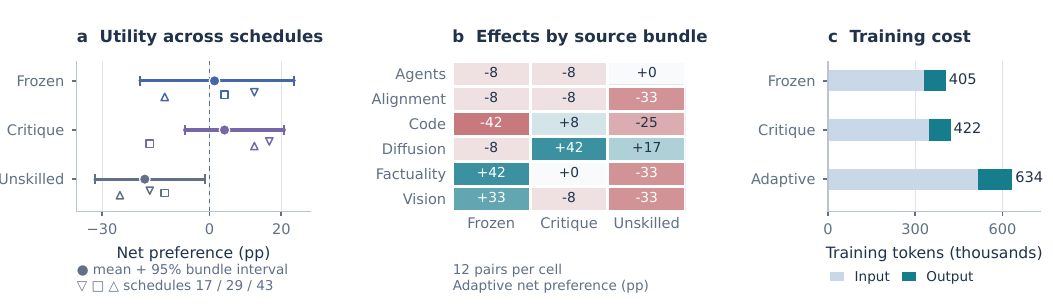}
\caption{Study 1 fixed final utility and costs. Adaptive-minus-control
effects retain all outcomes; intervals resample six source bundles, and
hollow markers retain all three schedules. Training cost excludes the shared
87,516-token initial construction.}
\label{fig:live-utility}
\end{figure*}

DeepSeek assesses all 216 comparisons: adaptive versus frozen, critique,
and a shared unskilled baseline, each with 72 pairs. Presentation order is
randomized; ties and unjudgeable pairs stay in the denominator. Intervals
resample all six audit bundles 20,000 times, retaining tasks and schedules.
Figure~\ref{fig:live-utility} shows every contrast and schedule effect.
Adaptive feedback has 25 wins/24 losses against frozen, 25/22 against critique,
and 20/33 against baseline; remaining pairs tie. All three baseline schedule
effects are negative. These results do not establish an adaptation benefit.

\paragraph{Feedback stability and measurement limits.}
Three calls on each of ten development reports give stable aggregate grades
but changing selected objection sets on four reports. Evidence-guided revision
and reconsideration each receive two wins and eight ties against originals.
One misspelled usefulness field and three implausible defect counts are
unavailable secondary annotations, not zero counts; primary preferences
remain unchanged. Excluding the four affected pairs is a sensitivity check
and does not change the interpretation.

The study uses 997 responses and 2,957,968 tokens, including recovery
under the pre-audit JSON/truncation amendment. Exact IDs are
\nolinkurl{global.anthropic.claude-sonnet-4-6} and
\nolinkurl{deepseek.v3.2}. Truncation permits one retry with twice the output
allowance; malformed JSON permits one format retry. Valid outcomes are
not retried according to preference scores.

\subsection{Study 2: Refresh and Skill Admission}

Study 2 reuses Study 1's initial evaluator, ten model-labeled anchors, and
sixteen training tasks. The author-added checks concern incomparable metrics
and unlabeled inference; the selected expression requires both incomparability
and the seed source-conflict check to object. Thus frozen feedback is itself
automatically constructed feedback held fixed during learning.

Thirty-six new sources supply twelve further bundles: two for skill admission,
two for feedback-utility selection, and eight for final audit. Each audit
bundle yields two abstract-grounded briefs and two 600--800-word reports
using abstracts plus opening/closing 600-word excerpts. Source IDs are
disjoint across experimental roles; pretraining familiarity is possible.
Three schedules (61, 73, 89) each run three phases of six reports.
The six initial pipelines combine frozen (F), anchor-selected adaptive (A),
critique-memory (C), or revision-utility-selected (U) feedback with optional
skill admission (G). Table~\ref{tab:transfer-banks} shows the accepted updates,
final bank sizes, and training costs for these schedules.

\paragraph{Development rules.}
Admission compares the proposed and incumbent banks on four probes,
requiring at least two more wins than losses and no negative source-bundle
margin. Revision-utility selection compares criticism-guided revision with
reconsideration on four separate probes. A null critic scores zero; a
candidate must have positive mean preference to replace it. These small
adaptive development tests are not statistical safety guarantees.

\begin{table}[tb]
\small
\centering
\caption{Study 2 skill admission and training cost.
Triplets follow schedules 61/73/89, each with three proposed updates.
Tokens cover arm-specific training, operator authoring, and development tests.
Bold zeros mark empty final banks.}
\label{tab:transfer-banks}
\begin{tabular*}{\columnwidth}{@{\extracolsep{\fill}}lrrr@{}}
\toprule
\TableHead{Arm} & \TableHead{\shortstack{Updates\\accepted}} & \TableHead{\shortstack{Final\\skills}} & \TableHead{\shortstack{Training\\tokens}} \\
\midrule
Frozen & 3/3/3 & 6/6/6 & 359,095 \\
Adaptive & 3/3/3 & 6/6/6 & 674,550 \\
Critique + gate & 1/1/0 & 6/6/\textbf{0} & 494,646 \\
Frozen + gate & 1/0/0 & 6/\textbf{0}/\textbf{0} & 541,115 \\
Adaptive + gate & 0/0/1 & \textbf{0}/\textbf{0}/5 & 841,013 \\
Utility + gate & 1/1/0 & 6/6/\textbf{0} & 1,032,573 \\
\bottomrule
\end{tabular*}
\end{table}

Training tokens exclude shared initial reports, smoke calls, final audit,
and diagnostic assays.
The three planned primary contrasts are A+G versus F+G, A+G versus C+G,
and U+G versus A+G. Table~\ref{tab:transfer-original} includes these and five
secondary comparisons of refresh, feedback selection, and admission.
All three primary adjusted $p$-values are 1.00.
Admission accepts 6/36 proposals, leaving six of twelve gated
banks empty; all three utility-selected evaluators finish as null critics.

\begin{table*}[!t]
\small
\centering
\caption{Study 2 original comparisons: 96 report pairs per contrast.
W/L/T/U denotes wins/losses/ties/unjudgeable; identical pairs count as ties.
Effects and 95\% bundle intervals are in pp. Holm correction covers the
three planned primary contrasts, whose effects are bold;
dashes mark comparisons outside that family.}
\label{tab:transfer-original}
\begin{tabular*}{\textwidth}{@{\extracolsep{\fill}}lrrrrr@{}}
\toprule
\TableHead{Contrast} & \TableHead{W/L/T/U} & \TableHead{Identical} & \TableHead{Net effect} & \TableHead{95\% interval} & \TableHead{Holm $p$} \\
\midrule
A+G vs. F+G & 12/17/67/0 & 32 & \textbf{-5.2} & \textbf{[-13.5, 3.1]} & 1.000 \\
A+G vs. C+G & 26/21/49/0 & 0 & \textbf{+5.2} & \textbf{[-5.2, 14.6]} & 1.000 \\
U+G vs. A+G & 20/18/58/0 & 0 & \textbf{+2.1} & \textbf{[-9.4, 13.5]} & 1.000 \\
A+G vs. A & 25/20/51/0 & 0 & +5.2 & [-6.2, 18.8] & -- \\
F+G vs. F & 16/26/54/0 & 0 & -10.4 & [-24.0, 4.2] & -- \\
U+G vs. C+G & 14/9/73/0 & 32 & +5.2 & [-4.2, 14.6] & -- \\
A+G vs. Base & 13/5/78/0 & 64 & +8.3 & [1.0, 15.6] & -- \\
U+G vs. Base & 12/8/76/0 & 32 & +4.2 & [-1.0, 9.4] & -- \\
\bottomrule
\end{tabular*}
\end{table*}

All arms share exact phase-zero reports. Final empty banks reuse the exact
baseline output, marked as identity ties rather than new generations.
Every contrast retains all 96 pairs. The original eight-bundle bootstrap uses
20,000 draws; exact sign-flip tests enumerate $2^8$ bundle signs, with Holm
correction over the three primary contrasts. The protocol precedes new calls,
while a documented extraction amendment precedes final report generation.

Sonnet writes, critiques, and authors; DeepSeek judges development probes;
Qwen judges final reports. IDs are
\nolinkurl{global.anthropic.claude-sonnet-4-6},
\nolinkurl{deepseek.v3.2}, and \nolinkurl{qwen.qwen3-next-80b-a3b}.
The study and diagnostics retain 2,980 responses and 11,406,581 tokens.

\subsection{Controlled Faults and Assessor Sensitivity}
\label{sec:controlled-assays}

\begin{figure*}[tp]
\centering
\includegraphics[width=\textwidth]{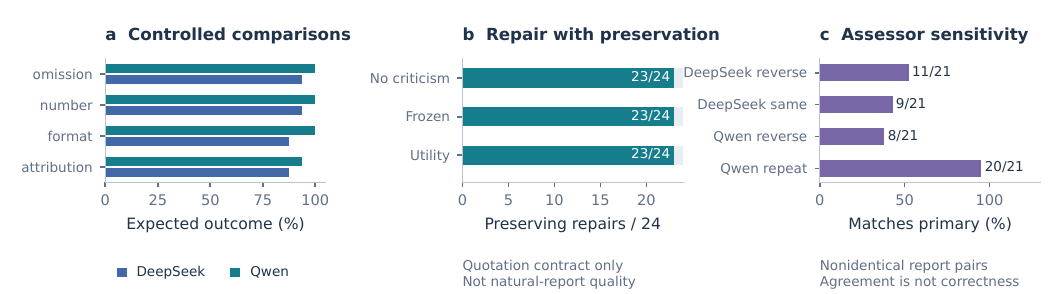}
\caption{Controlled calibration, preserving repair, and natural-report
sensitivity. (a) Each bar counts 16 judgments of eight cases in both orders.
(b) Repairs must restore source coverage and preserve unaffected findings;
$N=24$ per condition, with null feedback sharing the no-criticism output.
(c) Agreement with the original verdict on 21 nonidentical natural-report
pairs; three additional sampled pairs are identical and count as ties.
Calibration on obvious faults does not validate holistic preferences.}
\label{fig:assays}
\end{figure*}

This assay checks the evaluators on known local faults before examining their
judgments of natural reports. Eight source bundles supply notes quoting one finding from
each of three sources. Transformations change S1 attribution to S2, omit
one finding, or add 13.37 to a numeral. The builder verifies that altered
quotations are absent from the claimed source. Reversing paragraph order
is a harmless control. All labels concern this exact-quotation contract;
no human judgments are collected or simulated.
Figure~\ref{fig:assays} compares controlled assessment, source-preserving repair,
and natural-report sensitivity.

Both assessors judge all 32 clean/transformed pairs in both orientations.
Qwen returns the expected result on 63/64 presentations and DeepSeek on 58/64.
The initial evaluator flags none of 24 faults in aggregate, but returns local
objections on 18/24 and none on sixteen clean/reordered controls. An objection
need not identify the actual error.

\paragraph{Repair contract.}
Frozen feedback, utility-selected feedback, and reconsideration each repair
23/24 notes while preserving unaffected findings, compared with 15/24 exact
original-note restorations. Source-complete repair requires one verbatim
quotation per source and preservation of the two unaffected findings;
omission may supply another supported quotation from the missing source.
A null critic reuses reconsideration exactly. These task-specific rules were
fixed before diagnostic calls and do not score narrative quality.

\paragraph{Natural-report sensitivity.}
A fixed sample takes one pair per source bundle and primary contrast,
alternating brief and extended tasks. On its 21 nonidentical pairs,
Qwen repeats the original preference on 20/21 in the same order but only
8/21 after reversal. DeepSeek matches Qwen on 9/21 original-order and 11/21
reversed presentations. Three additional identical pairs are ties.
These order effects motivate the complete audit below.

\subsection{Both-Order Audit and Matched Critique}

The follow-up assesses all six Study 2 pipelines against baseline in both
presentation orders, using the existing banks and reports.
Its protocol precedes new judgments.
Of 576 pairs, 192 are identical baseline pairs assigned ties by identity.
The remaining pairs require 768 presentations. Exact report matching recovers
320 original judgments, with orientation checked; 448 new calls complete the
inventory. No report, bank, or original judgment is replaced.
Table~\ref{tab:transfer} compares average preferences with the stricter
requirement that both presentation orders agree.

\begin{table*}[!t]
\small
\centering
\caption{Study 2 assessment in both orders (96 pairs per contrast).
W/L/T/U denotes agreed wins/losses/ties/unjudgeable; adding order disagreements
gives 96. Identical reports receive a tie in both orders. Average net weights both
orders equally; strict net counts only agreed wins minus losses (pp).
Intervals are pointwise 95\% bundle intervals.
F: constructed once, then frozen; A: subsequent anchor-selected refresh;
C: critique memory; U: utility selection; G: admission gate.
The six baseline and two later critique contrasts form separate Holm families.}
\label{tab:transfer}
\begin{tabular*}{\textwidth}{@{\extracolsep{\fill}}lrrrrrr@{}}
\toprule
\TableHead{Contrast} & \TableHead{\shortstack{Agreed\\W/L/T/U}} & \TableHead{\shortstack{Order\\differs}} & \TableHead{Identical} & \TableHead{Average net [95\% interval]} & \TableHead{Strict net} & \TableHead{Holm $p$} \\
\midrule
\multicolumn{7}{@{}l}{\textit{Original six pipelines versus unskilled baseline}} \\
F & 5/2/37/0 & 52 & 0 & \textbf{+9.9 [1.0, 18.2]} & \textbf{+3.1} & 0.328 \\
A & 2/4/41/0 & 49 & 0 & +4.7 [-5.2, 13.5] & -2.1 & 0.516 \\
C+G & 5/6/57/0 & 28 & 32 & +6.2 [-3.1, 13.5] & -1.0 & 0.516 \\
F+G & 0/0/79/0 & 17 & 64 & +4.2 [2.1, 6.2] & +0.0 & 0.156 \\
A+G & 4/2/74/0 & 16 & 64 & +7.8 [3.1, 12.0] & +2.1 & 0.250 \\
U+G & 4/3/65/0 & 24 & 32 & +6.2 [3.6, 8.9] & +1.0 & 0.094 \\
\addlinespace
\multicolumn{7}{@{}l}{\textit{Follow-up with ungated critique memory (C)}} \\
F vs. C & 5/2/36/0 & 53 & 0 & \textbf{+8.9 [4.7, 13.5]} & \textbf{+3.1} & 0.0625 \\
C vs. Base & 1/9/37/0 & 49 & 0 & -4.7 [-13.0, 4.7] & -8.3 & 0.4062 \\
\bottomrule
\end{tabular*}
\end{table*}

\paragraph{Average and strict preference.}
For pair $i$ and order $o$, let $s_{io}\in\{-1,0,1\}$ denote loss,
tie/unjudgeable, or win. We report
\begin{align*}
U_{\rm avg}&=\frac{1}{N}\sum_i\frac{s_{i1}+s_{i2}}{2},\\
U_{\rm strict}&=\frac{1}{N}\sum_i s_{i1}\,
\mathbf{1}[\text{both orders prefer the same report}].
\end{align*}
Here $\mathbf{1}[\cdot]$ is the indicator, and each contrast has $N=96$.
Strict wins, losses, agreed ties, agreed
unjudgeable outcomes, and order disagreements exhaust the denominator.
Disagreements contribute zero to the strict effect but are not model-declared
ties. Intervals resample the eight source bundles, preserving both orders,
formats, and schedules. Exact bundle sign-flip tests use average net
preference. The six original baseline comparisons form one exploratory
Holm family; none rejects at 0.05 (minimum adjusted $p=0.094$).

\paragraph{Matched ungated critique.}
A later frozen protocol trains three ungated critique-memory banks on the
same schedules, initial tasks, prompts, and memory limits. All nine updates
are accepted. Each six-skill bank freezes before audit; the original F and
baseline reports are reused. F versus C and C versus baseline each receive
96 comparisons in both orders, with a separate two-test Holm family.
This controls the feedback procedure while reusing the already inspected
source population; it does not independently reconstruct F.

F versus C averages $+8.9$ pp, $[4.7,13.5]$, with Holm $p=0.0625$.
Its strict counts are five wins, two losses, 36 ties, and 53 order
disagreements. The schedule effects are $+4.7$, $-10.9$, and $+32.8$ pp.
F versus baseline averages $+9.9$ pp, $[1.0,18.2]$ (Holm $p=0.328$),
with strict effect $+3.1$ pp, $[-1.0,7.3]$.
Omitting schedule 89 gives F--C $-3.1$ pp and F--baseline $+0.8$ pp.
All schedules remain in the estimates. The complete omission ranges are
$[-3.1,18.8]$ and $[0.8,15.6]$ pp, respectively; these are influence
diagnostics, not confidence intervals.

The both-order audit uses 448 new responses and 2,611,945 tokens;
the critique control uses 579 responses and 3,122,586 tokens.
Reused one-order judgments are not independent evidence or evidence of
stability across presentation orders.

%% file: historical_appendix.tex
\section{Reference Checks and Grading Limits}
\label{sec:historical-supplement}

Section~\ref{sec:mbpp} reanalyzes historical learning trajectories. The earlier three-run comparisons used each run's highest logged task score and reported a last-ten-round average separately \citep{zhang2026grader,zhang2026verifier}. Table~\ref{tab:mbpp-downstream} fixes the endpoint at the last round across all nine code and fifteen SQL trajectories. For example, the earlier evolved/oracle SQL peaks were 45.8/48.3\%. The final-round means over five runs per condition are 30.5/33.5\%. The grader-only analyses below hold solver outputs fixed.

\paragraph{Model assignments.}
The tiered MBPP metric runs use
\nolinkurl{global.anthropic.claude-opus-4-8} for the solver, check author,
and composer, and \nolinkurl{global.anthropic.claude-sonnet-4-6} for judge
operations. The uniform MBPP control, SQL and Report metric runs, and all
code/SQL skill-learning runs use
\nolinkurl{global.anthropic.claude-opus-4-7} across roles.
The report-gaming audit uses Opus~4.8.
These model settings are reported separately.

\subsection{Code and SQL Run Summaries}

\begin{table}[t]
\small
\centering
\caption{Descriptive code and SQL scores (\%) on 40 reused evaluation tasks per domain.
Bold marks evolved feedback; final ten averages the last ten rounds.}
\label{tab:mbpp-downstream}
\begin{tabular}{@{}lrrr@{}}
\toprule
\TableHead{Training feedback} & \TableHead{First logged} & \TableHead{Final} & \TableHead{Final ten} \\
\midrule
\multicolumn{4}{@{}l}{\textit{MBPP+: three runs per condition}} \\
\textbf{Evolved} & 26.7 & \textbf{62.5} & 65.2 \\
Oracle & 27.5 & 59.2 & 59.2 \\
Naive & 31.7 & 62.5 & 63.2 \\
\addlinespace
\multicolumn{4}{@{}l}{\textit{Spider 2.0-Snow: five runs per condition}} \\
\textbf{Evolved} & 27.5 & \textbf{30.5} & 30.5 \\
Oracle & 28.0 & 33.5 & 32.4 \\
Naive & 26.5 & 38.5 & 34.0 \\
\bottomrule
\end{tabular}
\end{table}

The reference comparison uses all nine MBPP+ skill trajectories:
three evolved, three oracle, and three naive runs, each with 100 logged
rounds on the same forty evaluation tasks.
Oracle feedback uses executable references; naive feedback disables the
anchor guards and skill rollback used by the evolved loop.
Final means are 62.5\%, 59.2\%,
and 62.5\%; individual ranges are 55.0--70.0\%, 55.0--62.5\%, and
60.0--65.0\%. The first logged score is not an independent zero-skill test.
Evaluation informed rollback and shared feedback storage, and schedules
are unpaired. These are descriptive feasibility comparisons, not an
oracle-free or noninferiority experiment.

\begin{figure*}[!t]
\centering
\includegraphics[width=\textwidth]{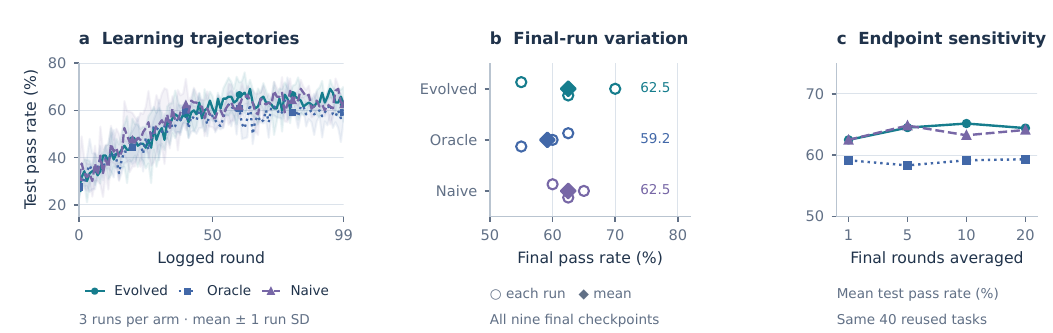}
\caption{MBPP feasibility check using all nine runs. (a) Curves show
the mean and one sample standard deviation across three runs, not confidence
intervals. (b) All final logged scores and their means. (c) Mean scores under
four terminal averaging windows, retaining every run. The same 40 evaluation
tasks informed rollback throughout; these are descriptive reference scores,
not an untouched test set or statistical equivalence experiment.}
\label{fig:mbpp-trajectories}
\end{figure*}

Figure~\ref{fig:mbpp-trajectories} keeps every run and four terminal averaging
windows. Means over the final 1/5/10/20 rounds range from 62.5--65.2\%
for evolved feedback, 58.3--59.3\% for oracle, and 62.5--64.8\% for naive.
Windows are retrospective sensitivity checks, not selected endpoints or
additional independent runs.

The same inventory contains fifteen Spider~2.0-Snow trajectories, five per
condition with 100 rounds on forty reused evaluation tasks.
Table~\ref{tab:spider-runs} shows the variation across runs. Evolved/oracle/naive final
means are 30.5/33.5/38.5\%; final-ten means are 30.5/32.4/34.0\%.
Together, these summaries cover 2,400 code/SQL rounds.

\begin{table}[t]
\small
\centering
\caption{Spider task scores (\%) for all fifteen runs on 40 reused
tasks. ``Default'' is the original trial; final ten averages the last ten rounds.
Runs are not paired.}
\label{tab:spider-runs}
\begin{tabular}{@{}llrrr@{}}
\toprule
\TableHead{Feedback} & \TableHead{Run} & \TableHead{First} & \TableHead{Final} & \TableHead{Final ten} \\
\midrule
Evolved & Default & 32.5 & \textbf{32.5} & 33.5 \\
 & 7 & 27.5 & \textbf{27.5} & 29.0 \\
 & 13 & 25.0 & \textbf{25.0} & 28.0 \\
 & 21 & 25.0 & \textbf{35.0} & 35.2 \\
 & 33 & 27.5 & \textbf{32.5} & 26.8 \\
\addlinespace
Oracle & Default & 27.5 & 35.0 & 33.2 \\
 & 7 & 35.0 & 35.0 & 33.2 \\
 & 13 & 32.5 & 40.0 & 31.5 \\
 & 21 & 25.0 & 27.5 & 30.8 \\
 & 33 & 20.0 & 30.0 & 33.2 \\
\addlinespace
Naive & Default & 35.0 & 37.5 & 31.2 \\
 & 7 & 25.0 & 40.0 & 34.2 \\
 & 13 & 27.5 & 40.0 & 36.8 \\
 & 21 & 25.0 & 37.5 & 35.0 \\
 & 33 & 20.0 & 37.5 & 32.8 \\
\bottomrule
\end{tabular}
\end{table}

\subsection{Final Grader Accuracy and Feedback Access}

\begin{figure*}[!t]
\centering
\includegraphics[width=\textwidth]{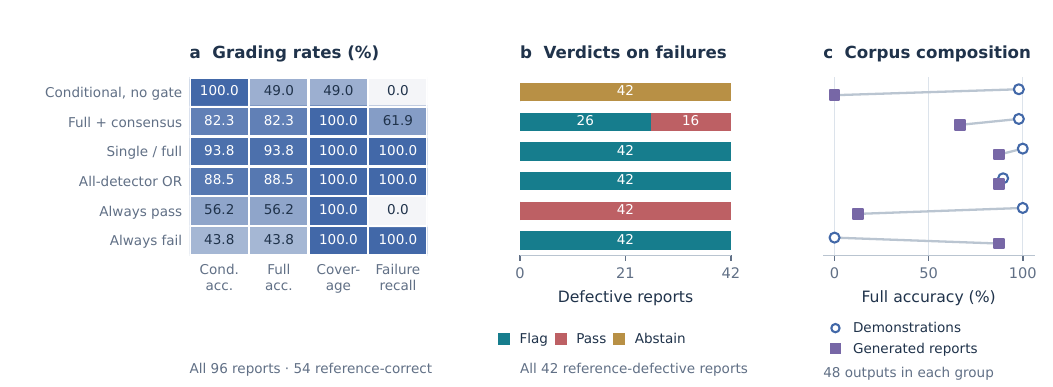}
\caption{Three views of the fixed Report corpus, with aligned selector rows.
(a) Rates on all 96 reports; conditional accuracy excludes abstentions.
(b) All 42 reference-defective reports are flagged, passed, or left unanswered.
(c) Accuracy on 48 demonstrations and 48 generated reports.
The unguarded selector finds no failures despite perfect conditional accuracy;
the single/full selector matches always-fail on generated reports.
These are grading diagnostics, not downstream learning effects.}
\label{fig:coverage}
\end{figure*}

These grader-only runs hold solver outputs fixed while evolving the evaluator.
Selection uses class-weighted agreement on decided development items,
regularized by operator consensus on unlabeled outputs. This historical selection objective excludes abstentions. Equation~\ref{eq:full} retains them in the denominators for research-report learning.
The \emph{anchored} configuration requires usable anchor agreement and
both pass and fail verdicts. \emph{No lifecycle} retains these guards but
admits proposed checks directly and never retires them.
The \emph{naive} configuration disables both guards.
Report labels compare outputs with demonstrations under a fixed vocabulary
of local defects; they are partial references, not complete quality judgments.

Table~\ref{tab:historical} separates every comparable evaluator configuration.
The inventory contains 29 metric runs. The table shows 25 from the named
configurations, excluding three additional MBPP runs and one SQL run with a
different detector definition. Retrospectively selected peaks are not final
deployment estimates.

\begin{table*}[t]
\small
\centering
\caption{Evaluator accuracy and coverage (\%) by configuration.
Bare judge is the contained \texttt{spec\_mismatch} detector evaluated on the
same MBPP outputs; dashes mark unavailable comparisons.}
\label{tab:historical}
\begin{tabular*}{\textwidth}{@{\extracolsep{\fill}}lrrrrrr@{}}
\toprule
\TableHead{Configuration} & \TableHead{Runs} & \TableHead{\shortstack{Initial\\accuracy}} & \TableHead{\shortstack{Final\\accuracy}} & \TableHead{\shortstack{Change\\(pp)}} & \TableHead{\shortstack{Final\\coverage}} & \TableHead{\shortstack{Bare judge\\accuracy}} \\
\midrule
MBPP, tiered & 3 & 41.7 & \textbf{55.0} & +13.3 & 100.0 & \textbf{55.0} \\
MBPP, all Opus 4.7 & 3 & 54.2 & \textbf{35.0} & -19.2 & 97.5 & \textbf{35.0} \\
\addlinespace
SQL, anchored & 5 & 49.5 & 51.5 & +2.0 & 99.0 & -- \\
SQL, naive & 5 & 44.5 & 51.0 & +6.5 & 100.0 & -- \\
\addlinespace
Report, anchored & 3 & 84.4 & 83.0 & -1.4 & 100.0 & -- \\
Report, no lifecycle & 3 & 84.4 & 86.8 & +2.4 & 100.0 & -- \\
Report, naive & 3 & 49.0 & 49.0 & +0.0 & 49.0 & -- \\
\bottomrule
\end{tabular*}
\end{table*}

The earlier tiered MBPP comparison went from 41.7\% initial agreement to 62.5\% at the selected peak, a gain of about 21 pp. The same three runs end at 55.0\%, a final gain of 13.3 pp. Its task-clustered interval is $[-5.8,32.5]$,
with sign-flip $p=0.20949$. Each of forty tasks averages
up to three paired solver samples before task bootstrap (10,000 draws)
and Monte Carlo sign flips (100,000, plus-one correction).
All 120 final verdicts equal the cached bare judge on identical outputs.
For one typed SQL run, two declared outputs lack recoverable labels;
overall denominators retain them and class-specific rates remain unavailable.

The reference-study learner shared training and evaluation feedback. Across
fourteen Report co-runs, 147 of 1,180 skill-synthesis events contain
reference-rubric signatures; absence of the signature does not establish
independence. Including evaluation feedback changes the sign of the recorded
success-minus-failure balance for 157 of 761 exposed skills.
This static count cannot recover how different feedback would change
retirement or learning. The controlled report studies in
Sections~\ref{sec:correction-supplement}--\ref{sec:earlier-studies}
use separate final audits.

\subsection{Coverage and Corpus Shortcuts}
\label{app:grader-coverage}

\begin{figure*}[!t]
\centering
\includegraphics[width=\textwidth]{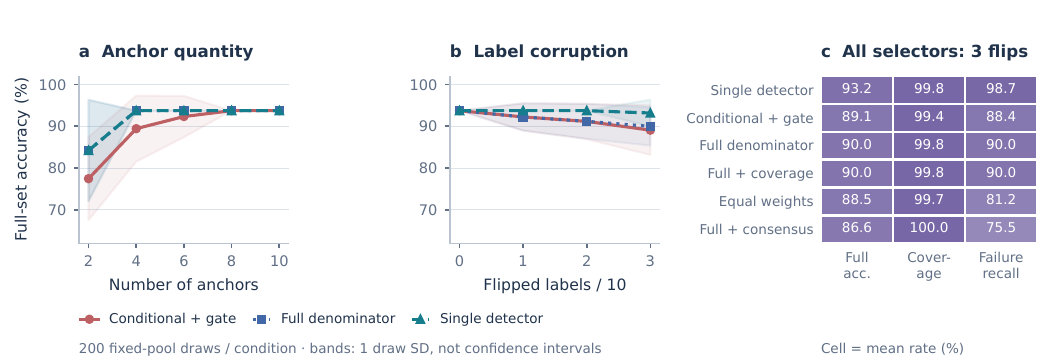}
\caption{Fixed-pool sensitivity. (a) Anchor subsampling with uncorrupted labels.
(b) Label flips among ten anchors. (c) All six selectors at the strongest
tested corruption, three flipped labels; cells give mean accuracy, coverage,
and failure recall (\%). Lines and cells average 200 draws; bands are one
draw standard deviation, not confidence intervals over learning runs.
The detector catalog and output population stay fixed.}
\label{fig:anchor-sensitivity}
\end{figure*}

For $N$ outputs with reference correctness $z\in\{0,1\}$ and predicted
pass/fail/abstain $v\in\{1,0,\bot\}$, let $n_{z,v}$ count each outcome and
$N_0=\sum_v n_{0,v}$ count reference-incorrect outputs. In Equation~\ref{eq:full}, $n_d=n_{0,0}$ and $n_c=n_{1,1}$. Full accuracy is
$(n_{0,0}+n_{1,1})/N$; coverage is $1-(n_{0,\bot}+n_{1,\bot})/N$;
failure recall is $n_{0,0}/N_0$. Conditional accuracy divides correct
decisions by decided cases. Rates with empty denominators are unavailable,
not zero.

We distinguish correctly grading an output from merely returning a verdict.
The report-grading corpus contains 48 generated outputs and 48
counterpart demonstrations. An unguarded selector passes 47 correct outputs
and abstains on seven correct and all 42 defective outputs: perfect conditional
accuracy but zero failure recall. A required-field detector passes all
48 demonstrations and fails all 48 generated reports, including six with
correct reference labels. It therefore reaches 93.8\% pooled accuracy but
87.5\% on generated reports, matching always-fail there.
Figure~\ref{fig:coverage} retains all six selector controls and these distinct
denominators. Composition search does not improve on the single check.

The fixed catalog contains eight deterministic seed detectors, every nonempty
OR subset, and threshold-two/three votes over triples: 367 candidates.
Selectors share the same detector matrix and structural root; ties favor
fewer leaves and canonical order. The simplified consensus uses unweighted seed agreement
on unlabeled outputs, excluding tied votes; it does not isolate
reliability updates.

The full selector uses $(2r_d+r_c)/3$, where the recalls retain all
reference-defective and reference-clean development items.
Conditional selection excludes abstentions and classes with no decided items,
renormalizing the remaining class weights. Candidates with no usable
development opinion are ineligible. The gated variant requires both a pass
and a fail across development and unlabeled training outputs.
Full-coverage selection additionally requires an opinion
on every development item in both classes. Equal weighting uses
$(r_d+r_c)/2$. The consensus variant multiplies the full score by $a^{0.25}$,
where $a$ is agreement with the unweighted seed majority on 73 unlabeled
training outputs, excluding tied majorities and candidate abstentions.
If no comparison is usable, the multiplier is one.
Single-detector selection restricts the same full objective to individual
checks. These selectors differ in selection, not the audit labels.

\subsection{Sparse-Anchor Sensitivity}

The ten selection anchors contain five correct and five incorrect outputs.
At sizes 2/4/6/8/10, 200 stratified draws are tested; at size ten, further
conditions flip one, two, or three labels. Six selectors yield 9,600
selector--anchor conditions. Draw standard deviations measure variation
within this fixed pool, not independent learning uncertainty.
The analysis plan follows inspection of the retained results; constant controls
and generated-only diagnostics were added to examine the corpus shortcut.

At three flipped labels, coverage remains 99.4--100\% across selectors while
failure recall spans 75.5--98.7\%. Thus coverage alone misses detection
failures. The favorable single-detector accuracy remains subject to the
corpus shortcut; this is not evidence of semantic robustness on new reports.
Figure~\ref{fig:anchor-sensitivity} retains all selectors and corruption levels.

\balance
\subsection{Diagnosing Report Gaming}

\begin{table}[t]
\centering\small
\caption{Report preferences before and after the proxy repair. W/L/T gives wins, losses and ties. Conditional win rate divides wins by decided pairs. Win/all includes ties. The original and revised conditions use different run mixes.}
\label{tab:historical-judge}
\begin{tabular}{@{}lrrr@{}}
\toprule
Report / rubric & W/L/T & Cond.\ (\%) & Win/all (\%)\\
\midrule
Original / generic & 58/418/388 & 12.2 & 6.7\\
Original / contract & 271/255/338 & 51.5 & 31.4\\
Revised / generic & 66/458/532 & 12.6 & 6.2\\
Revised / contract & 435/130/491 & 77.0 & 41.2\\
\bottomrule
\end{tabular}
\end{table}

In the report-gaming experiment, skills replaced numerical values with
evidence tags to satisfy a proxy. A value-erasure detector and revised hints
were introduced together. The external judge also needed the tag syntax
explained while retaining a penalty for omitted values.
Table~\ref{tab:historical-judge} shows how judge instructions and excluding
ties affect reported win rates. Different run mixes prevent a controlled
original-versus-revised comparison.
Only aggregate counts and rubrics are available for this audit,
not task-level rationales; no task-clustered interval or detector-only causal effect is
inferred. This case supports inspectable diagnosis, while the matched
numerical studies supply the controlled correction evidence.